\documentclass[lettersize,journal]{IEEEtran}
\IEEEoverridecommandlockouts
\usepackage[T1]{fontenc}
\usepackage{newunicodechar}
\newunicodechar{—}{---}
\newunicodechar{–}{--}
\newunicodechar{’}{'}
\makeatletter
\def\@IEEEsectpunct{\ \,}
\makeatother
\usepackage{amsmath,amsfonts}
\usepackage{algorithmic}
\usepackage{algorithm}
\usepackage{array}
\usepackage[caption=false,font=normalsize,labelfont=sf,textfont=sf]{subfig}
\usepackage{textcomp}
\usepackage{stfloats}
\usepackage{url}
\usepackage{verbatim}
\usepackage{graphicx}
\usepackage{cite}
\usepackage{graphicx}
\usepackage{booktabs}
\usepackage{multirow}
\usepackage{subfig}
\usepackage{wrapfig}
\usepackage[table]{xcolor}
\usepackage{bm}
\definecolor{cvprblue}{RGB}{0,112,192}

\begin{document}

\title{Generative Prompting with Diffusion for Recurring-Domain Continual Adaptation}

\author{Ziqiang Wang,
Li Gu,
Zhixiang Chi,
Zhi Liu,~\IEEEmembership{Senior Member,~IEEE}, 
Konstantinos N Plataniotis,~\IEEEmembership{Fellow, IEEE},
and Yang Wang 
\thanks{Ziqiang Wang, Li Gu, and Yang Wang are with the Department of Computer Science and Software Engineering, Concordia University, Montréal, QC, Canada, and also with Mila – Quebec Artificial Intelligence Institute, Montréal, QC, Canada (email: ziqiang.wang@mail.concordia.ca; li.gu@mail.concordia.ca; yang.wang@concordia.ca).}
\thanks{Zhixiang Chi and Konstantinos N Plataniotis are with Edward S. Rogers Sr. Department of Electrical and Computer Engineering, University of Toronto, Toronto, ON, Canada (email: zhixiang.chi@mail.utoronto.ca; kostas@ece.utoronto.ca).}
\thanks{Zhi Liu is with the School of Communication and Information Engineering, Shanghai University, Shanghai 200444, China (email: liuzhisjtu@163.com).}
\thanks{Corresponding authors: Yang Wang, Konstantinos N Plataniotis, and Zhi Liu.}
}

\markboth{IEEE Transactions on Multimedia}%
{Wang \MakeLowercase{\textit{et al.}}: Generative Prompting with Diffusion for Recurring-Domain Continual Adaptation}

\IEEEpubid{\begin{minipage}{\textwidth}\ \\[12pt]\centering\footnotesize
This work has been accepted for publication in IEEE Transactions on Multimedia.
\copyright~2026 IEEE. Personal use of this material is permitted. Permission from IEEE must be obtained for all other uses, in any current or future media, including reprinting/republishing this material for advertising or promotional purposes, creating new collective works, for resale or redistribution to servers or lists, or reuse of any copyrighted component of this work in other works.
\end{minipage}}

\maketitle

\begin{abstract}
Machine learning models deployed in dynamic environments often face distribution shifts that are not entirely novel but instead recurring and long-term. To capture this practical scenario, we introduce Recurring-Domain Continual Adaptation (RDCA), where models are trained on multiple domains and then deployed in sequential streams in which these domains recur over time. Because such recurrences can be anticipated, RDCA seeks to reuse domain-specific knowledge without retraining whenever a domain reappears. Although continual Test-Time Adaptation (TTA) also operates on sequential test streams, it assumes that each domain is unseen, i.e., out-of-distribution (OOD). When applied to RDCA, its online unsupervised training is dispensable (there are no novel domains to learn), unstable (errors accumulate across recurrences), and inefficient (backpropagation through large models is costly). To overcome these issues, we propose DiffPrompt, a diffusion-based prompt generation framework that produces domain-specific prompts to guide a frozen vision foundation model. A conditional diffusion model learns the distribution of prompts across domains during training and generates prompts conditioned on incoming data batches during deployment. Experiments on DomainNet and ImageNet-C show that DiffPrompt achieves stable and efficient adaptation on streams of recurring in-distribution domains, outperforming empirical risk minimization (ERM) and continual TTA baselines and validating RDCA as a realistic and non-trivial setting.
\end{abstract}

\begin{IEEEkeywords}
Prompt generation, recurring-domain continual adaptation, diffusion model, foundation model
\end{IEEEkeywords}

\section{Introduction}

Modern machine learning models must operate in dynamic environments where data distributions evolve over time. In many real-world deployments, these shifts are not entirely novel but instead recurring and long-term. For example, autonomous driving systems repeatedly encounter similar conditions across day–night cycles and seasonal weather changes; mobile vision systems face recurring app usage patterns; and surveillance models adapt to periodic lighting and crowd variations. These scenarios highlight the need for models to retain and efficiently reuse domain knowledge whenever a previously encountered distribution reappears.

\begin{figure*}[t]
  \centering
  \includegraphics[width=0.8\linewidth]{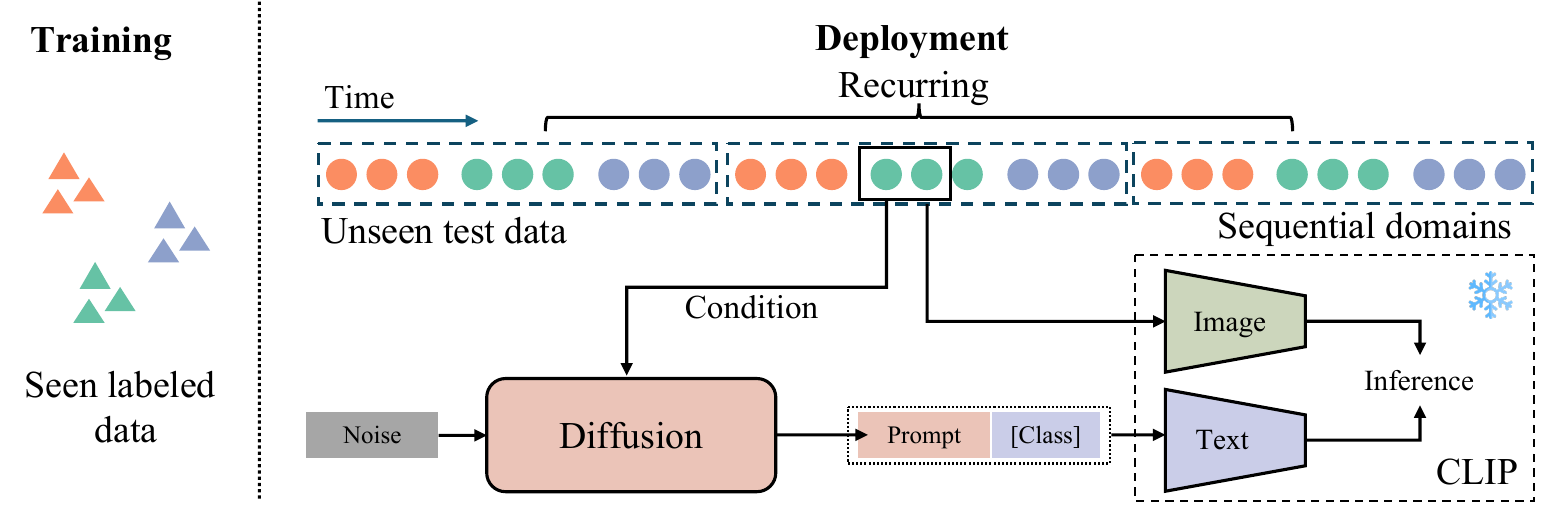}
  \caption{This work studies scenarios where a model operates in data streams with sequential and recurring domains. Different colors represent different domains. The deployment part illustrates the adaptation workflow of the proposed DiffPrompt method, where a diffusion model generates domain-specific prompts conditioned on incoming data to guide a frozen foundation model. }
  \label{fig:intro}
\end{figure*}

To address such practical scenarios, we introduce Recurring-Domain Continual Adaptation (RDCA). In RDCA, a model is trained on data from multiple domains and then deployed in a sequential stream where these domains recur over time, as illustrated in Figure~\ref{fig:intro}. Since such recurrences can be anticipated, RDCA assumes that training samples from these domains are available before deployment. The central challenge is to leverage this prior knowledge for stable and efficient adaptation during deployment, without retraining the model each time a domain reappears. We name this setting ``Recurring-Domain'' to emphasize that the distinguishing assumption is the \emph{recurrence of in-distribution domains} at deployment, in contrast to the unseen-domain focus of test-time adaptation. RDCA thus captures a realistic property of deployment data streams: domains are not always unseen, but instead frequently recur.

Existing research settings only partially reflect this reality. Continual learning primarily addresses catastrophic forgetting when learning new tasks sequentially~\cite{mccloskey1989catastrophic, french1999catastrophic, kirkpatrick2017overcoming, wang2024comprehensive}, but it does not model the ability to efficiently recall and adapt to recurring domains at test time. The most closely related setting is continual Test-Time Adaptation (TTA)~\cite{wang2022CoTTA}, which also models sequential domains but assumes that each domain is out-of-distribution (OOD) during deployment. By contrast, RDCA focuses on in-distribution (ID) recurring domains—all domains are observed during training, yet the model must repeatedly adapt to unseen test samples from them during deployment. This difference exposes a fundamental mismatch between continual TTA and the needs of RDCA: optimization-based TTA methods are tailored for unseen OOD shifts, relying on online unsupervised training. Under the ID recurring-domain scenario of RDCA, however, such training is \textbf{dispensable} (since no novel domain needs to be learned), \textbf{unstable} (due to error accumulation across recurrences as shown in Table~\ref{tab:recurring_domainnet}), and \textbf{inefficient} (due to the high cost of backpropagation in large foundation models).

\IEEEpubidadjcol

To address these issues, we propose DiffPrompt. We take inspiration from the prompt-tuning paradigm~\cite{lester2021power, li2021prefix, zhou2022coop, jia2022vpt}, which adapts foundation models by optimizing only the learnable prompt vectors while keeping the backbone frozen. Building on this idea, we design a diffusion-based prompt generation framework that enables vision foundation models, such as CLIP~\cite{2021CLIP}, to adapt to long-term sequential domains under resource constraints.
Specifically, DiffPrompt employs a diffusion model as a domain prompt generator, directly sampling prompts through an iterative denoising process conditioned on incoming batches of data. Training proceeds in two stages: prompt collection and diffusion training. The first stage encapsulates each domain’s distribution through a set of learnable prompt samples, where domain-specific knowledge is encoded. The second stage trains a conditional latent diffusion model on these prompt samples, enabling the generation of domain-specific prompts from Gaussian noise conditioned on image batches during deployment (Figure~\ref{fig:intro}). This generative approach offers two key advantages: (1) it models a distribution of prompts rather than relying on a single one, improving robustness; and (2) it eliminates the need for gradient backpropagation through the backbone by substituting iterative online optimization with a generative conditional inference pass, thereby achieving resource efficiency.

We evaluate DiffPrompt against multiple baseline methods under the proposed RDCA setting, including the non-adapted Empirical Risk Minimization (ERM)~\cite{vapnik1998erm} and several continual TTA methods~\cite{wang2022CoTTA, dobler2023RMT, yuan2023RoTTA}. Results not only demonstrate the effectiveness of DiffPrompt but also validate that RDCA is a non-trivial and realistic deployment scenario—one that existing settings do not adequately capture.

Overall, our work makes three contributions. \textbf{First}, we introduce a novel problem setting, Recurring-Domain Continual Adaptation, which emphasizes the evaluation of long-term sequential, recurring, and in-distribution domains in real-world scenarios. \textbf{Second}, we propose a framework that formulates the continual adaptation process as generating domain-specific prompts via a diffusion-based generative approach. Diffusion models have been successfully applied to generating inputs (e.g., images~\cite{he2023diff_synthetic}), outputs (e.g., bounding boxes~\cite{chen2023diffusiondet}, semantic labels~\cite{tan2022semantic_diff}), and neural network parameters~\cite{erkocc2023hyper_diff_nerf}. Our work is the first to show that diffusion models can also be used to generate prompts for continual adaptation. \textbf{Finally}, we conduct extensive experiments that demonstrate the effectiveness of the proposed method against various baselines and analyze its behavior on novel domains, its sensitivity to the conditioning batch size, and its inference latency.

\section{Related Work}
\label{related_work}

\subsection{Prompt Tuning and Adaptation}
Prompting~\cite{petroni2019language, brown2020gpt, lester2021the_power, li2021prefixtuning, liu2021prefixtuning2, yao2023v_l_prompt, zhu2023prompt_aligned, chi2025learning, 10268993, 10239444, 10418536} has emerged as a crucial technique for enhancing the performance of pre-trained models in various downstream tasks. Radford et al.~\cite{2021CLIP} introduce CLIP, a powerful vision-language model that uses textual prompts to guide image classification. Following this, CoOp~\cite{zhou2022coop} proposes to adapt CLIP by learning textual prompts on the text encoder. CoCoOp~\cite{zhou2022cocoop} extends CoOp by conditioning the prompt on the input image to improve performance. VPT~\cite{jia2022vpt} introduces fine-tuning prompts on Vision Transformers~\cite{dosovitskiy2021vit} to adapt to downstream tasks. More recently, VDPG~\cite{chiadapting} learns to generate domain-specific prompts to adapt a frozen CLIP model for few-shot test-time domain adaptation.
Collectively, these works explore transferring foundation models to specific tasks and domains through prompt tuning. This paradigm involves tuning only a small number of parameters associated with the input, delivering efficiency and preserving the pre-trained backbone models.

\subsection{Continual Adaptation}
Several studies~\cite{hoffman2014continuous, wul2018evolving, Volpi_2021_continual_adapt, liu2020evolving, kumar2020evolving} investigate evolving domain adaptation, where the target domain changes over time. Extending Test-Time Adaptation (TTA)~\cite{wang2021tent, boudiaf2022LAME, niu2023SAR, wang2024datta}, a recent line of research known as continual TTA focuses on continually adapting a source model to a sequence of previously unseen target domains~\cite{wang2022CoTTA}. These methods are mainly based on a teacher-student self-training framework and utilize source-prototype pulling~\cite{dobler2023RMT} and resampling~\cite{yuan2023RoTTA} strategies to improve stability.
The RDCA setting in our work differs from continual TTA in its focus. Continual TTA aims to prevent performance degradation across sequential domain shifts by learning from unseen domains during test time. In contrast, RDCA focuses on achieving stable and high performance by retrieving knowledge for each encountered seen domain during deployment.

\subsection{Continual Learning}
Continual learning addresses catastrophic forgetting, the performance degradation on old tasks when learning new ones~\cite{mccloskey1989catastrophic, french1999catastrophic, kirkpatrick2017overcoming, wang2024comprehensive, 10347466, 10520827, 10553275, 10891550, wang2022s, byunexpert}. Domain-incremental learning, a subset of continual learning, involves sequential domains and aims to balance performance across old and new domains~\cite{mirza2022efficient,shi2023unified}. Recent work has explored task-incremental continual learning of vision-language models via mixture-of-experts adapters~\cite{yu2024moeadapters}, and the use of test-time signals to mitigate forgetting, including adaptive retention and correction~\cite{chen2025arc} and a teacher-student framework with sparse parameter updates on test-time data~\cite{singh2024cftd}. In contrast, RDCA focuses on retrieving and utilizing knowledge of an old domain during test time, without learning new domains.

\subsection{Diffusion-Based Generation}
Denoising Diffusion Probabilistic Models (DDPM) have garnered significant attention for their ability to produce high-quality data through a process of iterative denoising~\cite{ho2020ddpm, luo2022understanding_diffusion, rombach2022stable_diffusion, dhariwal2021diff_beats_gan, peebles2023scale_diff, croitoru2023diff_survey_vision}. Several studies employ diffusion models for data augmentation~\cite{he2023diff_synthetic, trabucco2024diff_augmentation}, and these models are also explored for classification tasks~\cite{li2023diff_classifier, du2023protodiff, prabhudesai2024diffTTA}. Furthermore, recent research investigates the application of diffusion models for generating neural network weights~\cite{erkocc2023hyper_diff_nerf, nava2023hyper_diff, wang2024nndiffusion}. Some work also utilizes diffusion models to generate bounding boxes for object detection~\cite{chen2023diffusiondet} and to enhance the quality of semantic segmentation~\cite{tan2022semantic_diff}. Most directly related to our work in method, Diff-Prompt~\cite{yan2025diffprompt} also uses a diffusion model to generate prompts, but for vision-language tasks (e.g., referring expression comprehension) under per-sample mask supervision; in contrast, our DiffPrompt targets domain-aware prompt generation under recurring deployment streams without any per-sample supervision.

\section{Methodology}
\label{methodology}

\begin{figure*}[t]
  \centering
  \includegraphics[width=0.8\linewidth]{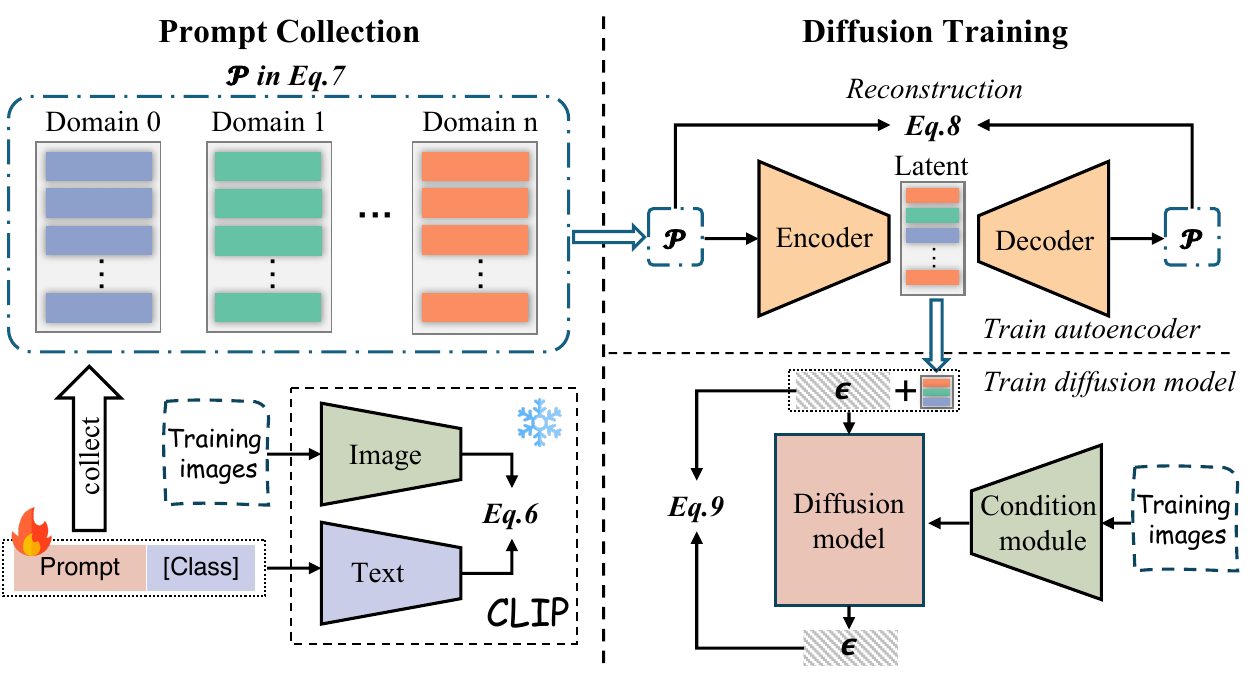}
  \caption{Overview of training. The training of DiffPrompt involves two stages: prompt collection (left) and diffusion training (right). In the prompt collection stage, a base model with trainable prompts is trained using the training sets from different domains to collect prompt samples. In diffusion training, these collected prompt samples are used to train a conditional latent diffusion model for prompt generation at deployment time. The deployment process is illustrated in Figure~\ref{fig:intro}.}
  \label{fig:overview}
\end{figure*}

We propose a diffusion-based prompt generation method to achieve stable and high-performance deployment of a foundation model on practical data streams involving sequential and recurring domains. Section~\ref{sec:3.1} introduces the preliminaries of the problem definition and diffusion models. Section~\ref{sec:3.2} describes the training procedure before deployment. Section~\ref{sec:3.3} introduces the diffusion condition module. Finally, Section~\ref{sec:3.4} covers the deployment of our method.

\subsection{Preliminaries}
\label{sec:3.1}
\subsubsection{Setting of Recurring-Domain Continual Adaptation}

Let \(\mathcal{D}_1, \mathcal{D}_2, \ldots, \mathcal{D}_n\) represent different domains, each with a corresponding training set \(\mathcal{D}_i^{\text{train}}\) and a test set \(\mathcal{D}_i^{\text{test}}\). During \textbf{training}, the model has access to the training sets \(\{\mathcal{D}_i^{\text{train}}\}_{i=1}^n\) from these multiple domains. During \textbf{deployment}, the model encounters test sets from these domains in a sequential and recurring manner. Let \(\mathcal{S} = \{\mathcal{D}_1, \mathcal{D}_2, \ldots, \mathcal{D}_n\}\) represent the sequence of domains. The test stream presents this sequence of domains, which recurs \(r\) times, as follows:
\begin{equation}
\begin{split}
    S^{test} &= \{ ( D_1^{test}, D_2^{test}, \ldots, D_n^{test} )_{1}, ( D_1^{test}, D_2^{test},   \\
    & \ldots, D_n^{test} )_{2}, \ldots, (D_1^{test}, D_2^{test}, \ldots, D_n^{test})_{r} \}
\end{split}
\end{equation}
Specifically, the model performs adaptation and inference on the data examples from each domain \( D_i^{\text{test}} \). We use the classification accuracy \( A_{i,j} \) as the evaluation metric, corresponding to the performance on the $i$-th domain during the \(j\)-th recurrence. In addition, we calculate the mean accuracy over the entire data stream as follows:
\begin{equation}
    \bar{A} = \frac{1}{nr} \sum_{j=1}^{r} \sum_{i=1}^{n} A_{i,j}.
\end{equation}
This setting reflects a common class of practical deployments. A deployed model typically handles data streams involving sequential and recurring domains over time. For example, autonomous driving systems process visual data across different weather conditions and throughout day-night cycles. Before deployment, we can collect data samples from these domains and learn relevant knowledge, enabling stable and high-performance deployments.

\subsubsection{Diffusion Models}

Diffusion models are a class of generative models that have shown remarkable capabilities in generating high-quality synthetic data. The core principle behind diffusion models involves two processes, known as the forward and reverse diffusion processes~\cite{ho2020ddpm, luo2022understanding_diffusion, rombach2022stable_diffusion}.

\paragraph{\bf Forward Diffusion.}
The original data is gradually noised in forward diffusion. Specifically, for data \( \bm{x}_0 \) sampled from the real distribution \( q(\bm{x}) \), the forward diffusion \( q(\bm{x}_{1:T} | \bm{x}_0) \) is a process of adding noise to the data with a Markov chain of \( T \) steps of \( q(\bm{x}_t|\bm{x}_{t-1}) \), at each of which Gaussian noise with variance \( \beta_t \) is added:
\begin{equation}
\begin{split}
    &q(\bm{x}_{1:T} | \bm{x}_0) = \prod_{t=1}^T q(\bm{x}_t | \bm{x}_{t-1}),~\text{where}~~q(\bm{x}_t | \bm{x}_{t-1})\\
    & = \mathcal{N}(\bm{x}_t; \bm{\mu}_t = \sqrt{1 - \beta_t} \bm{x}_{t-1}, \bm{\Sigma}_t = \beta_t \bm{I}),
\end{split}
\end{equation}
where \( \bm{\mu} \) and \( \bm{\Sigma} \) are the mean and variance, and \( \bm{I} \) is the identity matrix.

\paragraph{\bf Reverse Diffusion.}
The forward process adds noise incrementally until \( \bm{x}_T \) resembles isotropic Gaussian noise. Consequently, we can sample \( \bm{x}_T \) from a Gaussian distribution \( \mathcal{N}(0, \bm{I}) \) and conduct a reverse diffusion to generate a sample \( \bm{x} \sim q(\bm{x}) \). Because \( q(\bm{x}_{t-1} | \bm{x}_t) \) is intractable to compute, we use a neural network \( p_{\theta} \) parameterized with \( \theta \) to approximate it:
\begin{equation}
\begin{split}
    &p_{\theta}(\bm{x}_{0:T}) = p_{\theta}(\bm{x}_T) \prod_{t=1}^T p_{\theta}(\bm{x}_{t-1} | \bm{x}_t),~\text{where}~\\
    &p_{\theta}(\bm{x}_{t-1} | \bm{x}_t) = \mathcal{N}(\bm{x}_{t-1}; \bm{\mu}_\theta(\bm{x}_t, t), \bm{\Sigma}_\theta(\bm{x}_t, t)),
\end{split}
\end{equation}
where \( \bm{\mu}_\theta \) and \( \bm{\Sigma}_\theta \) are the Gaussian parameters predicted by the diffusion model.

The training of the diffusion model involves the optimization of the negative log-likelihood of the training data. A simplified version of the evidence lower bound is typically used as the objective function:
\begin{equation}
    \mathcal{L} = \mathbb{E}_{\bm{x}_0,t,\bm{\epsilon} \sim \mathcal{N}(0, \bm{I})}\left[\| \bm{\epsilon} - \bm{\epsilon}_\theta(\sqrt{\bar{\alpha}_t} \bm{x}_0 + \sqrt{1 - \bar{\alpha}_t} \bm{\epsilon}, t) \|^2\right],
\end{equation}
where \( \alpha_t = 1 - \beta_t \) and \( \bar{\alpha}_t = \prod_{s=1}^{t} \alpha_s \); \( \bm{\epsilon}_{\theta} \) is the neural network used to predict the noise \( \bm{\epsilon} \) at each time step \( t \).

\subsection{Overview of Training}
\label{sec:3.2}

There are two stages during the training of DiffPrompt: prompt collection and diffusion training, as illustrated in Figure~\ref{fig:overview}. In the prompt collection stage, we train a base model with trainable prompts using the training sets of different domains to collect prompt samples. In diffusion training, we train a diffusion model with the collected prompt samples for prompt generation at deployment time.

\paragraph{\bf Prompt Collection.}
We employ the foundation model CLIP~\cite{2021CLIP} as the base model. Building on it, we adopt trainable textual prompts~\cite{zhou2022coop} to realize adaptation for the model. For each domain in \(\{\mathcal{D}_i^{\text{train}}\}_{i=1}^n\), we train the base model using the cross-entropy loss:
\begin{equation}
    \mathcal{L}_{\text{CE}} = - \log \frac{\exp(\cos(\bm{F}, \bm{T}_{y}) / \tau)}{\sum_{j=1}^{C} \exp(\cos(\bm{F}, \bm{T}_j) / \tau)},
\end{equation}
where \( \bm{F} \) is the image encoder output; \( \bm{T}_j \) is the text encoder output for the \( j \)-th class out of \( C \) classes; \( \cos(\cdot, \cdot) \) denotes the cosine similarity, and \( \tau \) is a temperature parameter. Only the prompt is tunable, while the CLIP model itself is frozen. For each domain, we collect a set of fitted prompts from different epochs, expressed as:
\begin{equation}
    \mathcal{P} = \left\{ \mathcal{P}_k \mid k = 1 \sim n \right\}, ~ \text{where} ~ \mathcal{P}_k = \left\{ \bm{p}_{k,j} \mid j = 1 \sim m \right\},
\end{equation}
where \( m \) is the number of prompt samples for each domain.

\paragraph{\bf Diffusion Training.}
After collecting the prompt samples, we train a conditional latent diffusion model with them to learn the prompt-space distribution among different domains. We first train an unconditional denoising autoencoder \( f_{ae} \) to translate the prompts \( \mathcal{P} \) to a low-dimensional latent space. It is optimized using a reconstruction loss:
\begin{equation}
    \mathcal{L}_{ae} = \frac{1}{B} \sum_{i=1}^{B} \left\| \bm{p}_i - f_{ae}(\bm{p}_i, \bm{\xi}) \right\|^2,
\end{equation}
where \( \bm{p}_i \) represents the \( i \)-th prompt in a batch; \( \bm{\xi} \) is the random noise added to the input and the latent space; \( f_{ae}(\bm{p}_i, \bm{\xi}) \) is the reconstructed prompt from the autoencoder with added noise, and \( B \) is the batch size. The latent space aids in efficient and stable training~\cite{rombach2022stable_diffusion}.

In the latent space, we train an image-conditioned diffusion model using the prompt samples and training images. This process can be expressed as:
\begin{equation}
    \theta = \theta - \gamma \nabla_{\theta} \left\| \bm{\epsilon} - \bm{\epsilon}_\theta\left(\sqrt{\bar{\alpha}_t} \bm{v}_0 + \sqrt{1 - \bar{\alpha}_t} \bm{\epsilon}, t, \mathcal{C}(\bm{X}^{\text{train}})\right) \right\|^2.
\end{equation}
Here, \( \bm{v}_0 \) is the latent representation of the prompts, and \( \mathcal{C} \) is the designed condition module used to encode images into conditions, which will be described in Section~\ref{sec:3.3}. \( \bm{X}^{\text{train}} \) represents the training images from the corresponding domain associated with \( \bm{v}_0 \). \( \gamma \) is the learning rate.

\subsection{Feature Distribution as Condition}
\label{sec:3.3}

The condition module is designed to perceive domains in order to provide conditions that are sensitive to different domains. Domain adaptation research has established that domain shifts manifest as changes in the feature distributions extracted by discriminative models. A line of research focuses on overcoming this issue by forcing models to extract similar feature distributions from images of different domains to achieve domain adaptation~\cite{ganin2016domain_adversarial, ganin2015domain_backpropagation, sun2016coral}. In this work, however, we exploit this characteristic within the condition module; in other words, we use feature distributions as conditions.

Concretely, we employ a pre-trained image encoder from CLIP in the condition module. It produces features \( \bm{F} \) from the incoming batch of images from streams. Afterward, we compute the distribution statistics for the batch of features, adopting the mean and standard deviation as follows:
\begin{equation}
    \bm{\mu} = \frac{1}{c} \sum_{i=1}^{c} \bm{F}_i, \quad \bm{\sigma} = \sqrt{\frac{1}{c} \sum_{i=1}^{c} (\bm{F}_i - \bm{\mu})^2},
\end{equation}
where \( c \) is the batch size of images. We concatenate the mean and standard deviation as \( \text{concat}[\bm{\mu}, \bm{\sigma}] \) to serve as the conditions to be input to the diffusion model.

\subsection{Image-Conditioned Prompt Generation}
\label{sec:3.4}
At deployment time, as shown in Figure~\ref{fig:intro}, we sample prompts conditioned on batches of test images from test streams using the trained diffusion model through the reverse diffusion process:
\begin{equation}
    \bm{v}_{t-1} = \frac{1}{\sqrt{\alpha_t}} \left( \bm{v}_t - \frac{1-\alpha_t}{\sqrt{1-\bar{\alpha}_t}} \bm{\epsilon}_\theta(\bm{v}_t, t, \mathcal{C}(\bm{X}^{\text{test}})) \right) + \sigma_t \bm{z},
\end{equation}
where \( t = T,\ldots,1 \); \( \bm{v}_{T} \) and \( \bm{z} \) are random noise sampled from \(\mathcal{N}(0, \bm{I})\); \( \sigma_t \) comes from the noise schedule used in the forward diffusion process, and \( \bm{X}^{\text{test}} \) represents the test images. The generated prompts are assigned to the base model to adapt it to the current domain.

\section{Experiments}
\label{sec:experiments}

This section provides a detailed evaluation of our proposed DiffPrompt. We begin by describing the datasets used (Section~\ref{sec:datasets}) and the experimental setup (Section~\ref{sec:setup}). Next, we discuss the baselines against which our method is compared (Section~\ref{sec:baselines}) and provide implementation details to ensure reproducibility (Section~\ref{sec:implementation}). Following this, we present the comparison experiments (Section~\ref{sec:results}), and conduct ablation studies (Section~\ref{sec:ablations}) to verify whether DiffPrompt functions as intended.

\subsection{Datasets}
\label{sec:datasets}
We include two datasets in the experiments, DomainNet~\cite{peng2019domainnet} and ImageNet-C~\cite{robustbench}, which are widely used in domain adaptation and test-time adaptation tasks.

\paragraph{\bf DomainNet.} 
The dataset contains 6 domains: Clipart (clip), Infograph (info), Painting (paint), Quickdraw (quick), Real (real), and Sketch (sketch). It has 345 classes and is naturally class-imbalanced in each domain. We follow the official split to organize the training and test sets.

\paragraph{\bf ImageNet-C.}
This dataset is derived by applying various corruptions to the images in the validation set of ImageNet. There are 4 categories of corruptions (weather, noise, blur, digital) aimed at mimicking a range of natural environmental conditions that may be encountered during deployment. Following the RobustBench benchmark~\cite{robustbench}, we adopt 15 corruption domains, namely brightness (bri), frosted glass (gla), JPEG compression (jpe), contrast (con), defocus blur (def), impulse noise (imp), motion blur (mot), snow (sno), zoom blur (zoo), frost (fro), pixelation (pix), Gaussian noise (gau), elastic transformation (ela), shot noise (sho), and fog (fog). Similar to DomainNet, we adopt a \( 70\%/30\% \) split to obtain the training and test sets for each domain.

\begin{table*}[t]
  \centering
  \footnotesize
  \caption{Continual adaptation on test sets of 6 sequential domains in DomainNet. Accuracies are shown with standard deviations computed from multiple runs using different random seeds. TTA methods are evaluated using the ERM-trained model, ensuring a fair comparison. Some continual TTA methods only maintain the performance of ERM, while DiffPrompt demonstrates better deployment performance.}
  \setlength{\tabcolsep}{2.6mm}{
  \begin{tabular}{l|llllll|l}
    \toprule
    \textbf{Method}     & \textbf{clip}  & \textbf{info}  & \textbf{paint} & \textbf{quick}  & \textbf{real} & \textbf{sketch} & \textbf{Mean}  \\
    \midrule
    Zero-shot & 71.0   & 47.6   & 66.2   & 13.9  & 83.7   & 63.5  & 57.7 \\
    ERM       & 75.3   & 55.6   & 72.3   & 25.5  & 85.9   & 68.0  & 63.8 \\
    TPT & 76.5 & 59.4 & 73.9 & 24.0 & 86.4 & 69.4 & 64.9 \\
    TENT      & 75.4 \tiny{$\pm$0.01} & 53.6 \tiny{$\pm$0.02} & 69.5 \tiny{$\pm$0.04} & 1.8 \tiny{$\pm$0.05} & 84.4 \tiny{$\pm$0.02} & 50.4 \tiny{$\pm$1.80} & 55.9 \tiny{$\pm$0.30} \\
    SAR       & 75.0 \tiny{$\pm$0.03} & 53.5 \tiny{$\pm$0.09} & 69.8 \tiny{$\pm$0.07} & 11.7 \tiny{$\pm$0.84} & 85.0 \tiny{$\pm$0.17} & 65.1 \tiny{$\pm$0.40} & 60.0 \tiny{$\pm$0.19} \\
    CoTTA     & 75.3 \tiny{$\pm$0.03} & 55.4 \tiny{$\pm$0.02} & 72.2 \tiny{$\pm$0.06} & 23.4 \tiny{$\pm$0.58} & 85.4 \tiny{$\pm$0.28} & 67.2 \tiny{$\pm$0.37} & 63.2 \tiny{$\pm$0.22} \\
    RMT       & 74.7 \tiny{$\pm$0.18} & 55.0 \tiny{$\pm$0.15} & 70.8 \tiny{$\pm$0.35} & 20.0 \tiny{$\pm$1.76} & 85.9 \tiny{$\pm$0.16} & 67.6 \tiny{$\pm$0.41} & 62.4 \tiny{$\pm$0.48} \\
    RoTTA     & 75.4 \tiny{$\pm$0.05} & 55.5 \tiny{$\pm$0.05} & 72.1 \tiny{$\pm$0.08} & 22.6 \tiny{$\pm$1.24} & 85.5 \tiny{$\pm$0.22} & 67.5 \tiny{$\pm$0.30} & 63.1 \tiny{$\pm$0.30} \\
    \rowcolor{cvprblue!20}
    Ours      & \textbf{79.6} \tiny{$\pm$0.06} & \textbf{58.9} \tiny{$\pm$0.23} & \textbf{75.8} \tiny{$\pm$0.69} & \textbf{30.1} \tiny{$\pm$0.14} & \textbf{87.7} \tiny{$\pm$0.48} & \textbf{71.5} \tiny{$\pm$0.50} & \textbf{67.3} \tiny{$\pm$0.29} \\
    \bottomrule
  \end{tabular}}
  \label{tab:sequential_domainnet}
\end{table*}

\begin{table*}[t]
  \centering
  \footnotesize
  \caption{Continual adaptation on test sets from 15 sequential domains in ImageNet-C. TTA methods are evaluated using the ERM-trained model. Accuracy values are shown with standard deviations computed from multiple runs using different random seeds.}
  \begin{tabular}{p{1.25cm}|p{.34cm}p{.34cm}p{.34cm}p{.34cm}p{.34cm}p{.34cm}p{.34cm}p{.34cm}p{.34cm}p{.34cm}p{.34cm}p{.34cm}p{.34cm}p{.34cm}p{.4cm}|p{.55cm}}
    \toprule
    \textbf{Method}     & \textbf{bri}  & \textbf{gla}  & \textbf{jpe} & \textbf{con}  & \textbf{def} & \textbf{imp} & \textbf{mot}  & \textbf{sno}  & \textbf{zoo} & \textbf{fro}  & \textbf{pix} & \textbf{gau} & \textbf{ela}  & \textbf{sho} & \textbf{fog} & \textbf{Mean}  \\
    \midrule
    Zero-shot & 53.0   & 15.1   & 32.1   & 21.6  & 23.1  & 14.6  & 24.1   & 28.1  & 22.0  & 28.5  & 32.3  & 15.2  & 13.2  & 15.7  & 38.1  & 25.1 \\
    ERM       & 57.6   & 19.9   & 36.7   & 26.7  & 27.7  & 20.2  & 29.4   & 33.4  & 26.8  & 33.4  & 38.4  & 20.3  & 18.6  & 20.2  & 43.2  & 30.2 \\
    TENT      & 46.7 \tiny{$\pm$0.04} & 5.5 \tiny{$\pm$0.23} & 0.6 \tiny{$\pm$0.01} & 0.2 \tiny{$\pm$0.02} & 0.1 \tiny{$\pm$0.00} & 0.2 \tiny{$\pm$0.01} & 0.1 \tiny{$\pm$0.00} & 0.1 \tiny{$\pm$0.00} & 0.1 \tiny{$\pm$0.01} & 0.2 \tiny{$\pm$0.02} & 0.1 \tiny{$\pm$0.00} & 0.1 \tiny{$\pm$0.00} & 0.1 \tiny{$\pm$0.00} & 0.1 \tiny{$\pm$0.00} & 0.1 \tiny{$\pm$0.01} & 3.6 \tiny{$\pm$0.01} \\
    CoTTA     & 46.1 \tiny{$\pm$0.04} & 12.9 \tiny{$\pm$0.03} & 28.2 \tiny{$\pm$0.06} & 19.7 \tiny{$\pm$0.07} & 19.9 \tiny{$\pm$0.10} & 12.7 \tiny{$\pm$0.07} & 20.4 \tiny{$\pm$0.10} & 23.7 \tiny{$\pm$0.10} & 18.0 \tiny{$\pm$0.21} & 23.8 \tiny{$\pm$0.23} & 26.7 \tiny{$\pm$0.34} & 12.5 \tiny{$\pm$0.16} & 10.1 \tiny{$\pm$0.12} & 12.6 \tiny{$\pm$0.39} & 31.4 \tiny{$\pm$0.19} & 21.3 \tiny{$\pm$0.13} \\
    RoTTA     & 46.2 \tiny{$\pm$0.03} & 13.2 \tiny{$\pm$0.18} & 28.9 \tiny{$\pm$0.28} & 20.5 \tiny{$\pm$0.45} & 20.9 \tiny{$\pm$0.41} & 13.8 \tiny{$\pm$0.47} & 20.9 \tiny{$\pm$0.22} & 24.3 \tiny{$\pm$0.26} & 18.6 \tiny{$\pm$0.14} & 23.8 \tiny{$\pm$0.25} & 26.7 \tiny{$\pm$0.35} & 12.7 \tiny{$\pm$0.15} & 10.4 \tiny{$\pm$0.06} & 12.7 \tiny{$\pm$0.40} & 30.0 \tiny{$\pm$0.90} & 21.6 \tiny{$\pm$0.07} \\
    \rowcolor{cvprblue!20}
    Ours      & \textbf{60.8} \tiny{$\pm$0.00} & \textbf{21.0} \tiny{$\pm$0.00} & \textbf{38.4} \tiny{$\pm$0.05} & \textbf{27.9} \tiny{$\pm$0.05} & \textbf{28.3} \tiny{$\pm$0.00} & \textbf{20.9} \tiny{$\pm$0.05} & \textbf{30.5} \tiny{$\pm$0.05} & \textbf{35.4} \tiny{$\pm$0.04} & \textbf{28.3} \tiny{$\pm$0.00} & \textbf{34.6} \tiny{$\pm$0.05} & \textbf{39.4} \tiny{$\pm$0.05} & \textbf{20.4} \tiny{$\pm$0.00} & \textbf{22.0} \tiny{$\pm$0.04} & \textbf{20.8} \tiny{$\pm$0.05} & \textbf{45.5} \tiny{$\pm$0.00} & \textbf{31.6} \tiny{$\pm$0.01} \\
    \bottomrule
  \end{tabular}
  \label{tab:sequential_imagenetc}
\end{table*}

\subsection{Experimental Setup}
\label{sec:setup}

The experimental setting mimics a practical scenario where a model is deployed in data streams involving sequential and recurring domains. It has two parts. First, a sequence of domains is presented in streams, which is the same setup as recent continual TTA works~\cite{song2023ecotta, dobler2023RMT}, with associated experimental results detailed in Tables~\ref{tab:sequential_domainnet} and \ref{tab:sequential_imagenetc}. Second, the sequence of domains in the first part recurs 15 times in the stream, and the associated results are shown in Tables~\ref{tab:recurring_domainnet} and \ref{tab:recurring_imagenetc}. For all methods, we use the same base model, which is the ``ViT-B/16'' version of the CLIP model. All methods follow the paradigm of prompt tuning, where only the prompt is updated while CLIP's model parameters remain frozen. The batch size is uniformly set to 64. TTA methods are evaluated with the ERM-trained model, ensuring that all domains are seen.

\subsection{Baselines}
\label{sec:baselines}
We include eight baseline methods in the comparative experiments: Zero-shot, Empirical Risk Minimization (ERM), two fully test-time adaptation methods (TENT~\cite{wang2021tent} and SAR~\cite{niu2023SAR}), three representative continual test-time adaptation methods (RMT~\cite{dobler2023RMT}, CoTTA~\cite{wang2022CoTTA}, and RoTTA~\cite{yuan2023RoTTA}), and a test-time prompt-tuning method for CLIP (TPT~\cite{shu2022test}). 

\paragraph{\bf Zero-shot.} 
Zero-shot means that the base model, a pre-trained CLIP model, is directly evaluated on the test data streams. The prompt applied to the text encoder is the commonly used template ``a photo of a [CLASS]''.

\paragraph{\bf ERM.}
In this baseline, the CLIP model is trained with the training sets of all domains. The textual prompt is trainable while the CLIP model itself is frozen, as in CoOp~\cite{zhou2022coop}. The initialization of the prompt is the template ``a photo of a [CLASS]''. The training recipe is consistent with that in the prompt collection stage of our method. After training, the model with the trained prompt is evaluated on the test streams.

\paragraph{\bf TENT.}
TENT~\cite{wang2021tent} employs an unsupervised loss—entropy minimization—to optimize the model using each batch of test data. This approach enhances prediction confidence on the test data, enabling the model to adapt to the incoming data stream.

\paragraph{\bf TPT.}
TPT~\cite{shu2022test} is a test-time prompt-tuning method for CLIP. Instead of performing continual adaptation, it adapts the textual prompt for each test sample individually. Specifically, TPT augments the test image into a batch and optimizes the textual prompt with the batch using entropy minimization.

\paragraph{\bf SAR.}
SAR~\cite{niu2023SAR} introduces a selective and sharpness-aware entropy minimization loss, aiming to improve the reliability of online optimization using entropy minimization.

\paragraph{\bf CoTTA.}
CoTTA~\cite{wang2022CoTTA} uses a teacher-student self-training framework, where the student model is continually trained with the data in streams and pseudo labels from the teacher model. The teacher model is updated by an exponential moving average (EMA) of the student weights, and it produces the pseudo labels with test-time augmented input data. In the continual test-time adaptation setting, the method continually optimizes a source model in the streams of sequential target domains. In our experiments, for consistency with other baselines and our method, this method is evaluated starting from the ERM-trained model in streams.

\paragraph{\bf RMT.}
RMT~\cite{dobler2023RMT} adopts a teacher-student self-training framework similar to that of CoTTA while further introducing a contrastive learning method with computed source prototypes and a source replay strategy. In our experiments, we also use the ERM-trained model as the initialization for this method. We use the training sets to compute the prototypes and conduct the source replay. Due to memory constraints, we do not include the evaluation of this method on the ImageNet-C dataset (1000 classes) because it needs to simultaneously keep two computational graphs for backpropagation for two losses associated with two different inputs.

\paragraph{\bf RoTTA.}
RoTTA~\cite{yuan2023RoTTA} is also based on a teacher-student self-training framework while it introduces a resampling approach to enhance stability and performance in online streams. We also evaluate the method using the ERM-trained base model.

\subsection{Implementation Details}
\label{sec:implementation}
In the prompt collection stage, we tune the prompts for 100 epochs on the training set of each domain. Following \cite{wang2024nndiffusion}, we collect one prompt sample per epoch during the last 80 epochs, resulting in a total of 80 prompt samples per domain. We use the SGD optimizer with a learning rate of 0.003, a momentum of 0.9, and a weight decay of 0.0003. To prevent overfitting, a cosine learning rate scheduler with a warmup period of 2 epochs is applied.

In the diffusion training stage, we follow the autoencoder architecture in \cite{wang2024nndiffusion} for the latent space. For the diffusion model, we adopt an architecture similar to Stable Diffusion \cite{rombach2022stable_diffusion}, but we reduce the model size considering the prompt data scale and add linear layers at both input and output to fit the data to a 1D latent space. We use a linear \(\beta\) schedule with \(\beta_{\text{start}} = \text{0.0001}\), \(\beta_{\text{end}} = \text{0.02}\), and 1000 steps. For this stage, we use the AdamW optimizer~\cite{loshchilov2018adamw} with a weight decay of \(2\times10^{-6}\) and a learning rate of 0.003. Both stages can be performed on a single 20-GB GPU. The code will be made available online.

\subsection{Results}
\label{sec:results}

\begin{table*}[t]
  \centering
  \footnotesize
  \caption{Continual adaptation on a recurring 6-domain sequence in DomainNet, repeated 15 times. Continual TTA methods are evaluated using the ERM-trained model, with the numbers representing accuracy. While the following continual TTA methods show gradual degradation over the recurring sequences, our method demonstrates stability.}
  \begin{tabular}{l|ccccccccccccccc|c}
    \toprule
     \textbf{Method}     & \textbf{1}  & \textbf{2}  & \textbf{3} & \textbf{4}  & \textbf{5} & \textbf{6} & \textbf{7}  & \textbf{8}  & \textbf{9} & \textbf{10}  & \textbf{11} & \textbf{12} & \textbf{13}  & \textbf{14} & \textbf{15} & \textbf{Mean}  \\
    \midrule
     Zero-shot & 57.7  & 57.7  & 57.7  & 57.7  & 57.7  & 57.7  & 57.7  & 57.7  & 57.7  & 57.7  & 57.7  & 57.7  & 57.7  & 57.7  & 57.7  & 57.7 \\
     ERM       & 63.8  & 63.8  & 63.8  & 63.8  & 63.8  & 63.8  & 63.8  & 63.8  & 63.8  & 63.8  & 63.8  & 63.8  & 63.8  & 63.8  & 63.8  & 63.8 \\
     CoTTA     & 63.6  & 63.0  & 62.5  & 62.0  & 61.7  & 61.4  & 61.2   & 61.0  & 60.8  & 60.6  & 60.4  & 60.3  & 60.1  & 60.0  & 59.8  & 61.2 \\
     RMT       & 61.4  & 61.9  & 62.2  & 62.4  & 62.5  & 62.6  & 62.7   & 62.7  & 62.8  & 62.8  & 62.9  & 62.9  & 62.9  & 62.9  & 62.9  & 62.6 \\
     RoTTA     & 63.7  & 63.0  & 62.1  & 60.9  & 59.5  & 57.6  & 55.5   & 53.3  & 50.9  & 48.5  & 46.2  & 44.0  & 42.2  & 40.6  & 39.1  & 52.5 \\
    \rowcolor{cvprblue!20}
     Ours      & \textbf{67.2}  & \textbf{67.1}  & \textbf{67.1}  & \textbf{66.9}  & \textbf{67.2}  & \textbf{67.1}  & \textbf{67.0}   & \textbf{67.2}  & \textbf{66.9}  & \textbf{67.1}  & \textbf{67.3}  & \textbf{67.3}  & \textbf{67.1}  & \textbf{67.2}  & \textbf{67.2}  & \textbf{67.1}\\
    \bottomrule
  \end{tabular}
  \label{tab:recurring_domainnet}
\end{table*}

\begin{table*}[h]
  \centering
  \caption{Continual adaptation on a recurring 15-domain sequence in ImageNet-C. The sequence recurs 15 times. Continual TTA methods are evaluated using the ERM-trained model. The numbers represent accuracy.}
  \begin{tabular}{l|ccccccccccccccc|c}
    \toprule
     \textbf{Method}     & \textbf{1}  & \textbf{2}  & \textbf{3} & \textbf{4}  & \textbf{5} & \textbf{6} & \textbf{7}  & \textbf{8}  & \textbf{9} & \textbf{10}  & \textbf{11} & \textbf{12} & \textbf{13}  & \textbf{14} & \textbf{15} & \textbf{Mean}  \\
    \midrule
     Zero-shot & 25.1  & 25.1  & 25.1  & 25.1  & 25.1  & 25.1  & 25.1  & 25.1  & 25.1  & 25.1  & 25.1  & 25.1  & 25.1  & 25.1  & 25.1  & 25.1 \\
     ERM       & 30.2  & 30.2  & 30.2  & 30.2  & 30.2  & 30.2  & 30.2  & 30.2  & 30.2  & 30.2  & 30.2  & 30.2  & 30.2  & 30.2  & 30.2  & 30.2 \\
     CoTTA     & 21.5  & 21.3  & 20.7  & 20.0  & 19.1  & 18.3  & 17.5   & 16.8  & 16.1  & 15.4  & 14.8  & 14.2  & 13.7  & 13.2  & 12.7  & 17.0 \\
     RoTTA     & 21.6  & 21.4  & 19.9  & 18.6  & 17.7  & 16.9  & 16.3   & 15.7  & 15.2  & 14.7  & 14.3  & 13.9  & 13.6  & 13.2  & 12.9  & 16.4 \\
    \rowcolor{cvprblue!20}
     Ours      & \textbf{31.6}  & \textbf{31.6}  & \textbf{31.5}  & \textbf{31.6}  & \textbf{31.6}  & \textbf{31.6}  & \textbf{31.6}   & \textbf{31.6}  & \textbf{31.6}  & \textbf{31.6}  & \textbf{31.6}  & \textbf{31.6}  & \textbf{31.6}  & \textbf{31.6}  & \textbf{31.6}  & \textbf{31.6}\\
    \bottomrule
  \end{tabular}
  \label{tab:recurring_imagenetc}
\end{table*}

\paragraph{\bf On Sequential Domains.}
Tables~\ref{tab:sequential_domainnet} and \ref{tab:sequential_imagenetc} present the results of continual adaptation on sequential domains for DomainNet and ImageNet-C, respectively. 
We perform multiple runs with five different random seeds for the evaluation.
In Table~\ref{tab:sequential_domainnet}, TENT and SAR degrade the performance of the ERM-trained model in the stream under the prompt-tuning paradigm. Regarding continual TTA methods, CoTTA and RoTTA retain stable performance, aligning with the ERM-trained model. Although these methods can improve performance from the source to the target domain by learning from test-time data of unseen domains, they do not further enhance performance on ID sequential domains beyond the ERM-trained model. Continual TTA methods focus on learning from unseen domains to prevent model degradation while overlooking performance gains in in-distribution deployment. In contrast, our method demonstrates better deployment performance than the ERM baseline by \( 3.5\% \). In Table~\ref{tab:sequential_imagenetc}, the continual TTA methods fail to maintain the performance of the base model, while our generated prompts result in a \( 1.4\% \) improvement over the ERM-trained prompt. 

Unlike continual TTA baselines, which update prompts continuously along the data stream—leading to potential error accumulation—our approach generates separate prompts at each time step, ensuring stable adaptation. The effectiveness of our method depends on the severity of distribution shifts. For ImageNet-C, composed of 15 corruption types (e.g., brightness, contrast, defocus blur), the overall improvement is modest (+1.4\%), but larger gains are observed in certain corruptions, such as brightness (+3.2\%), elastic transformation (+3.4\%), and fog (+2.3\%), due to significant pixel-level variation. DomainNet presents more substantial shifts across domains with different image styles, resulting in a stronger average improvement.

\paragraph{\bf On Long-Term Recurring Streams.}
Tables~\ref{tab:recurring_domainnet} and \ref{tab:recurring_imagenetc} present results of continual adaptation on long-term sequential and recurring domains for DomainNet and ImageNet-C, respectively. Here, the domain sequence recurs 15 times. 
Because each domain recurs 15 times, each time with a different random seed, we run the long-term evaluation once.
CoTTA and RoTTA lead to gradually degraded performance along the recurring episodes. RMT presents stable accuracy approaching that of the ERM-trained model, benefiting from source-prototype pulling. Meanwhile, our method showcases stability with the recurring domain sequence and performs better than the ERM baseline.

\subsection{Ablation Studies}
\label{sec:ablations}

\begin{figure*}[t]
    \centering
    \subfloat[]{
        \includegraphics[width=0.35\linewidth]{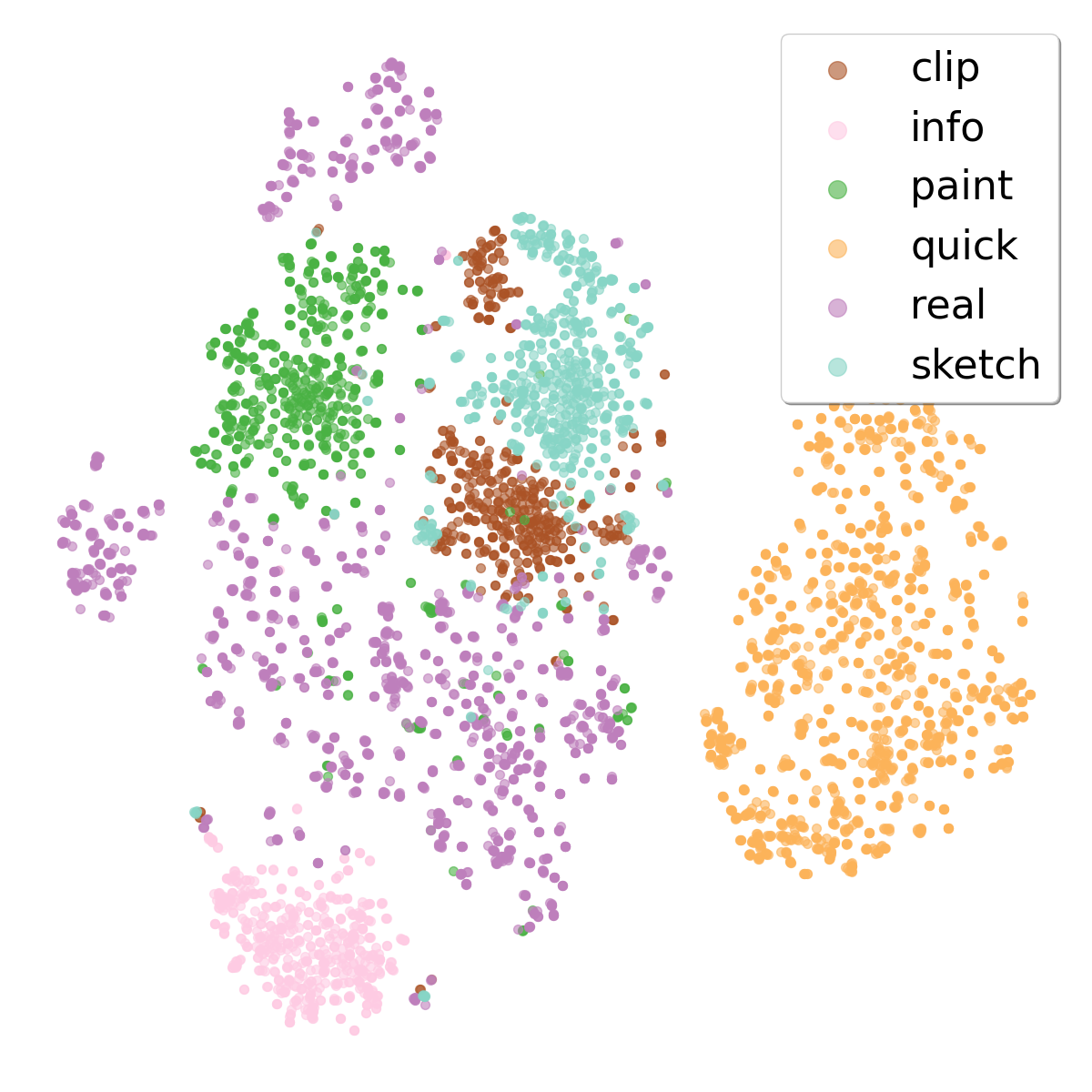}
        
        \label{fig:condition_output}
    }
    \hspace{1.1cm}
    \subfloat[]{
        \includegraphics[width=0.39\linewidth]{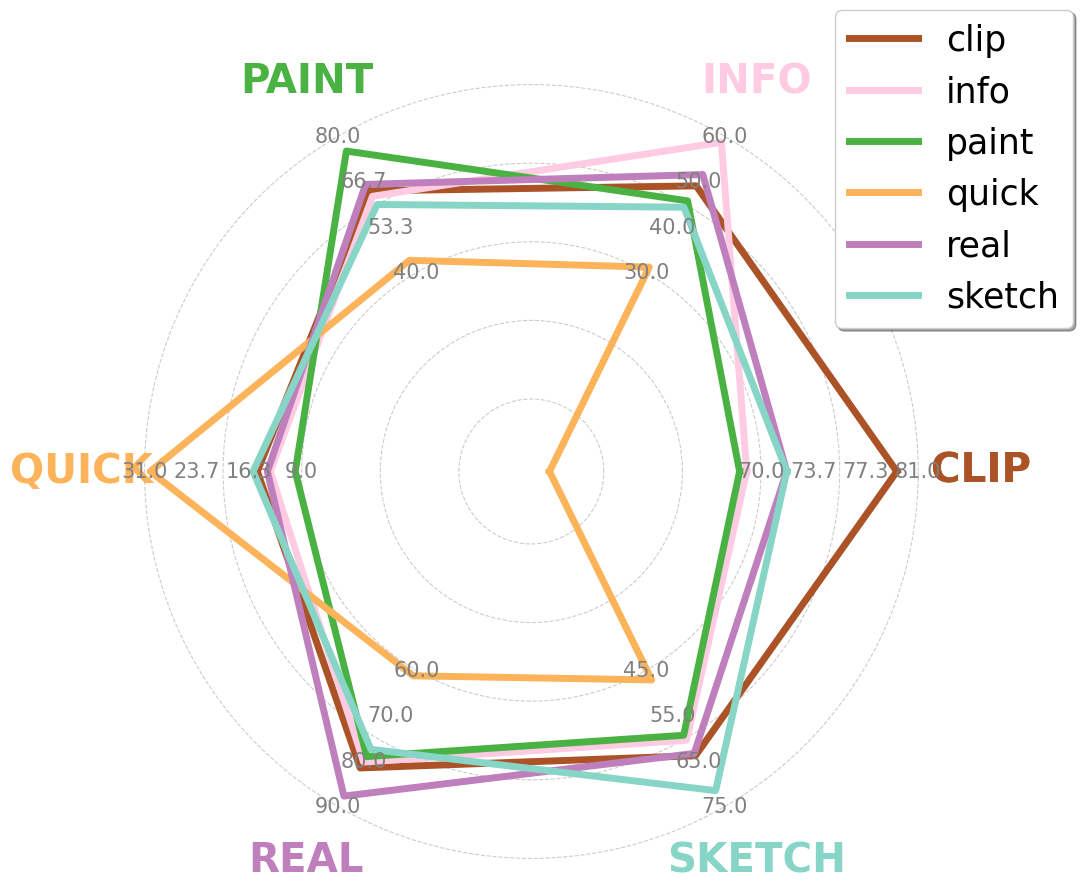}
        \label{fig:inter_domain_condition}
    }
    \caption{(a) Visualization of the conditions produced by the condition module.
    (b) Performance of generative prompts conditioned on images from different domains.
    Each color denotes a conditioning domain; prompts perform best when conditioned on the same domain as the test data.}
    \label{fig:condition_visualization}
\end{figure*}

\paragraph{\bf Does the Condition Module Perceive Different Domains?}
The condition module is designed to perceive different domains so that it can produce conditions from images to guide the diffusion process in a domain-aware manner. To verify this, we visualize the output conditions of the condition module fed with test images from different domains. As shown in the t-SNE visualization in Figure~\ref{fig:condition_output}, the conditions from test images of different domains present visually distinguishable distributions, which confirms that the condition module is domain-aware.
Furthermore, the overlapping areas between clusters of different colors, such as Sketch (cyan) and Clipart (brown), indicate that these domains share similarities. This similarity is confirmed by Figure~\ref{fig:inter_domain_condition}, which shows that when generated prompts from different domains are applied to each test domain, the prompt conditioned on Sketch images demonstrates the second-best performance on the Clipart domain, and vice versa.

\paragraph{\bf Are the Image-Conditioned Generative Prompts Domain-Specific?}
The generative prompts conditioned on the incoming batch of images are expected to be domain-specific and tailored to the current domain. To verify this, we conduct an inter-domain-condition experiment. Specifically, we test the generative prompts conditioned on images from one domain across the sequential domain streams. As shown in Figure~\ref{fig:inter_domain_condition}, each colored line represents a different domain of images that the prompt generation is conditioned on. The names surrounding the circles indicate the test domains. It can be observed that, for each test domain, the generative prompts conditioned on images from the same domain exhibit the best performance compared to those conditioned on images from other domains. This demonstrates that the generated prompts are domain-specific and well-suited for the encountered domain.

\begin{table}[ht]
  \centering
  \caption{Study on alternatives to the diffusion model. Results highlight the effectiveness of diffusion-based prompt generation compared to alternative methods.}
  \setlength{\tabcolsep}{1.5mm}{
  \begin{tabular}{l|cccccc|c}
    \toprule
    \textbf{Method}     & \textbf{clip}  & \textbf{info}  & \textbf{paint} & \textbf{quick}  & \textbf{real} & \textbf{sketch} & \textbf{Mean}  \\
    \midrule
    Hypernetwork  & 65.7   & 46.6   & 59.9   & 12.8  & 77.2   & 60.1  & 53.7 \\
    ERM for each & 76.5 & 57.7 & 72.9 & \textbf{30.2} & 87.1 & 70.2 & 65.8 \\
    \rowcolor{cvprblue!20}
    DiffPrompt      & \textbf{79.6} & \textbf{58.9}  & \textbf{75.8} & 30.1  & \textbf{87.7}  & \textbf{71.5}  & \textbf{67.3} \\
    \bottomrule
  \end{tabular}}
  \label{tab:hypernetwork}
\end{table}

\paragraph{\bf Study on Alternatives to the Diffusion Model.}
We design two alternatives to the diffusion model to validate its effectiveness in our framework. First, we replace the diffusion model with a custom hypernetwork baseline~\cite{ha2017hypernetworks}. Specifically, the hypernetwork uses CLIP's image encoder as the backbone and a linear layer to generate prompts. We train it following the procedure described in Section~\ref{sec:3.2} and present results on DomainNet in Table~\ref{tab:hypernetwork}. As a discriminative model, the hypernetwork baseline fails to capture the distribution of collected prompts, leading to inferior performance compared to the diffusion-based method.
Another alternative, ``ERM for each'', combines a domain classifier with domain-specific prompts trained via ERM. The classifier shares the same backbone as our condition module, with a classification head trained on the labeled set. At test time, it predicts the domain and selects the corresponding expert prompt. This baseline performs relatively well on the visually distinct Quickdraw domain but degrades on others due to misclassification errors. This comparison demonstrates the strength of diffusion-based prompt generation, which dynamically adapts to test-time inputs without requiring discrete domain labels.

\begin{table}[ht]
  \centering
  \caption{Comparison of GPU memory usage, computation cost, and model size. DiffPrompt demonstrates efficiency in both memory usage and computation cost.}
  \setlength{\tabcolsep}{1.5mm}{
  \begin{tabular}{l|ccc}
    \toprule
    \textbf{Method}    & \textbf{Memory}   & \textbf{Computation Cost} & \textbf{Model Size} \\
    \midrule
    TENT      & 12.6 GB  & 12.3 TFLOPs      & 523.5 MB \\
    CoTTA     & 15.5 GB  & 29.0 TFLOPs      & 523.5 MB \\
    RoTTA     & 14.3 GB  & 29.0 TFLOPs      & 523.5 MB \\
    RMT       & 24.4 GB  & 45.3 TFLOPs      & 523.5 MB \\
    \rowcolor{cvprblue!20}
    DiffPrompt & 3.4 GB   & 9.9 TFLOPs       & 523.5+183.1 MB \\
    \bottomrule
  \end{tabular}}
  \label{tab:Computation_resource}
\end{table}
\paragraph{\bf Computation Resources.} 
Table~\ref{tab:Computation_resource} reports the GPU memory, the computation cost for a batch of 64 DomainNet images, and the model size, measured with the PyTorch Profiler. The GPU memory and computation cost account for operations during adaptation and inference at test time. Our DiffPrompt requires fewer resources because prompt generation does not involve gradient backpropagation, despite the 1000 denoising steps in the diffusion model's inference. In contrast, the optimizer-based baselines require calculating the gradient of each CLIP parameter, and their total cost would continue to increase as CLIP scales up.
However, a drawback of DiffPrompt is its model size, as it requires saving an extra diffusion model for prompt generation beyond CLIP.

\paragraph{\bf Inference Latency.}
To complement the FLOP-based comparison, we also report wall-clock latency on a single NVIDIA RTX A4500 GPU. The 1000-step reverse diffusion takes $9.41{\pm}0.02$\,s per prompt sample, and the CoOp+CLIP forward pass (ViT-B/16, 345 classes) takes $763$\,ms per batch of 128 images. All accuracy results in this paper use the per-batch protocol, in which a new prompt is sampled from the conditioning statistics of every incoming batch. Latency is then dominated by diffusion sampling, $\sim$10.2\,s per batch, i.e., $\sim$80\,ms per image at $B{=}128$. Two directions could reduce this cost in practice. The first is to reuse a sampled prompt across consecutive batches from the same domain and to sample a new one only when a domain change is detected, e.g., by the domain shift detection of DA-TTA~\cite{wang2024datta}. Spread over a DomainNet test domain ($\sim$15\,000--52\,000 images, i.e., $\sim$115--407 batches at $B{=}128$), one sample would amortize to $\sim$6.2--6.7\,ms per image. The second is to replace the 1000-step sampler with a fast solver such as DDIM or DPM-Solver, which needs an order of magnitude fewer denoising steps. We leave both directions to future work.

\begin{figure}[h]
    \centering
    \includegraphics[width=0.95\linewidth]{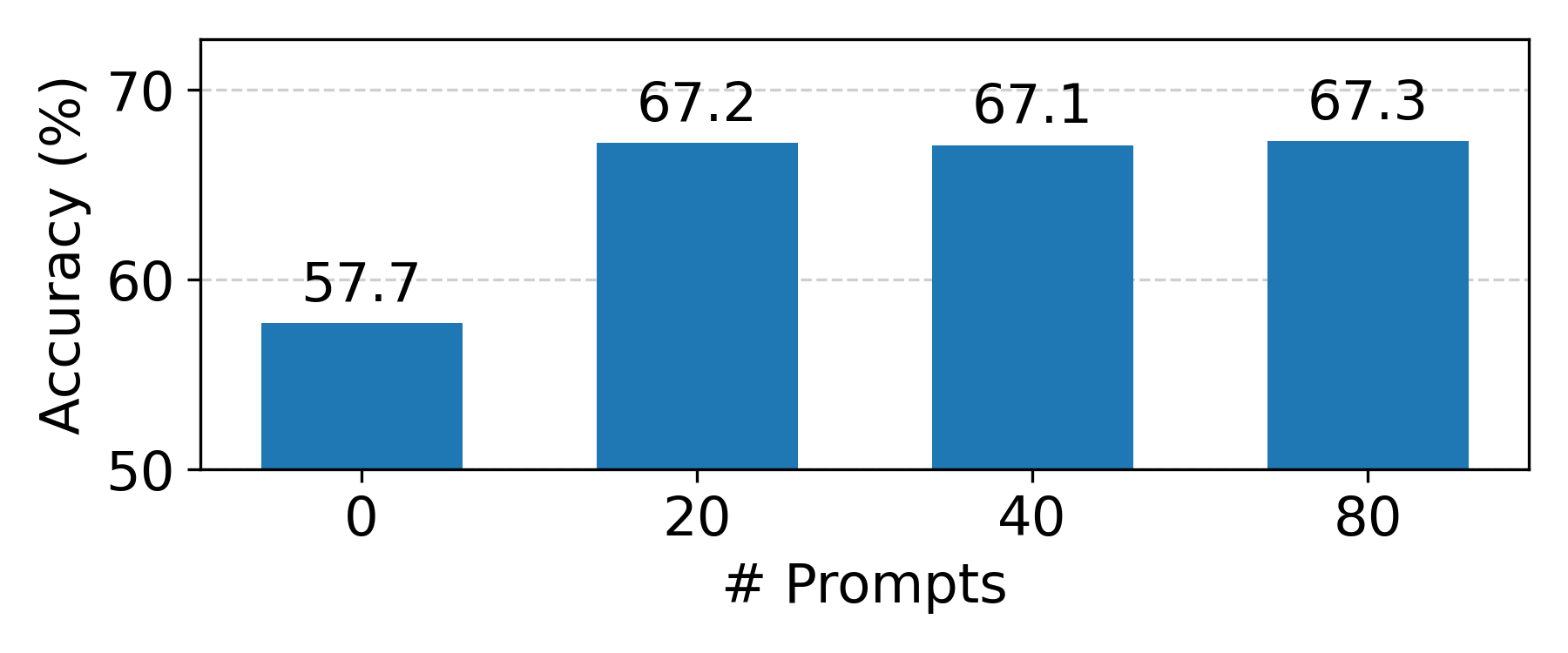}
    \caption{Sensitivity analysis on the number of prompts used during diffusion training.}
    \label{fig:prompt_count}
\end{figure}
\paragraph{\bf Number of Prompts.}
To analyze the sensitivity to the number of prompts used for diffusion training, we conduct ablation experiments with 20, 40, and 80 prompts (using the same random seed). As shown in Figure~\ref{fig:prompt_count}, the results with fewer prompts are slightly worse than those with 80, but the difference is small. Since the number of domains is relatively low (6), even 20 prompts per domain are sufficient to capture a reasonably diverse prompt distribution.

\paragraph{\bf Ablation on the Autoencoder.}
The use of an autoencoder (AE) to compress prompts into a latent space is a common design choice for image-based diffusion models, but prompts are themselves low-dimensional. To verify that the AE is essential in our setting, we train an alternative diffusion model directly in the 2048-d prompt space without the AE. To make the comparison fair, we use a diffusion architecture based on a multilayer perceptron (MLP) with a slightly larger parameter budget than the AE+UNet design (22M vs.\ 8.6M parameters), and keep the DDPM noise schedule, conditioning, EMA, optimizer, and training budget identical. We use an MLP rather than reusing our UNet because the UNet's input projection is fixed to the 12-d AE latent shape and cannot operate directly on 2048-d prompts without reintroducing a comparable bottleneck; MLPs are also the standard backbone for diffusion on unstructured high-dimensional vectors. The training loss of the no-AE variant plateaus at $\sim$0.53, whereas the AE-latent design reaches $\sim$0.04 under the same budget; the corresponding DomainNet top-1 accuracy is shown in Table~\ref{tab:ae_ablation}. The AE-latent design outperforms the no-AE variant by 23.7 points in mean accuracy, consistently across all six domains. The substantial gap indicates that, although prompts are nominally low-dimensional, modeling their distribution is much easier in a strongly compressed latent space than in the raw 2048-d input space.

\begin{table}[h]
  \centering
  \caption{Ablation on the autoencoder. Top-1 accuracy on DomainNet with vs.\ without the AE compressor. Without the AE, diffusion is run directly in 2048-d prompt space using an MLP backbone with a comparable parameter budget.}
  \setlength{\tabcolsep}{1.2mm}{
  \begin{tabular}{l|cccccc|c}
    \toprule
    \textbf{Variant}    & clip & info & paint & quick & real & sketch & \textbf{Mean} \\
    \midrule
    No AE (2048-d)      & 57.7 & 28.4 & 56.2 & 10.3 & 61.3 & 48.9 & 43.8 \\
    \rowcolor{cvprblue!20}
    Ours (AE-latent)    & 79.7 & 59.2 & 77.1 & 30.8 & 86.4 & 72.0 & 67.5 \\
    \bottomrule
  \end{tabular}}
  \label{tab:ae_ablation}
\end{table}

\begin{figure}[h]
    \centering
    \includegraphics[width=0.95\linewidth]{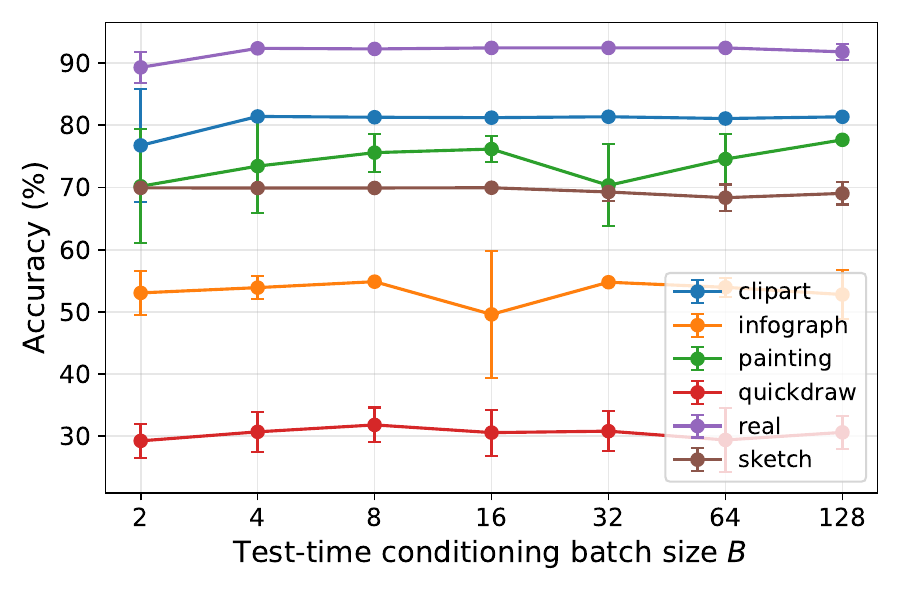}
    \caption{Test-time conditioning-batch-size sensitivity on DomainNet (top-1 accuracy vs.\ $B$). Mean accuracy is stable; across-trial standard deviation grows at small $B$.}
    \label{fig:bs_sweep}
\end{figure}

\paragraph{\bf Test-Time Batch-Size Sensitivity.}
DiffPrompt computes the conditioning vector from batch-level CLIP-feature statistics (mean and standard deviation), so we examine how the size of the conditioning batch affects the generated prompt. We sweep the test-time conditioning batch size $B \in \{2, 4, 8, 16, 32, 64, 128\}$ on DomainNet. For each $B$ and domain we draw 5 random conditioning batches, sample one prompt from each, and evaluate it on a fixed 2048-image subset of the corresponding test split, identical across trials. Figure~\ref{fig:bs_sweep} reports the mean and standard deviation over trials. For $B \geq 4$ the mean over domains stays within 66.5--67.6\% and the per-domain means show no systematic trend with $B$. At $B{=}2$ the mean over domains drops to 64.8\%, and the across-trial standard deviation reaches 9.1 points on \textit{clipart} and 9.2 points on \textit{painting} (0.4 and 4.0 points at $B{=}64$). These drops come from outlier prompts: one $B{=}2$ batch on \textit{clipart} yields 58.6\% accuracy against $\sim$81\% for the other trials, and two $B{=}2$ batches on \textit{painting} yield $\sim$59\% against $\sim$78\%. Since each trial draws a single stochastic sample from the diffusion model, such outliers also occur at larger $B$ (e.g., 29.1\% against $\sim$55\% for one $B{=}16$ batch on \textit{infograph}), but they are more frequent at $B{=}2$: 5 of 30 trials fall more than 5 points below the median accuracy of their domain at $B{=}128$, versus 1--4 of 30 for each $B \geq 4$. In the streaming protocol of Tables~\ref{tab:sequential_domainnet}--\ref{tab:recurring_imagenetc}, a new prompt is generated for every batch of 64 images, so a poor prompt affects a single batch. For deployments that receive only a few images per step, very small conditioning batches are a practical limitation (Section~\ref{sec:limitations}).

\paragraph{\bf Behavior on Novel Domains.}
RDCA assumes all domains observed at deployment also appear during prompt collection. To probe how DiffPrompt behaves when this assumption is violated, we run a leave-one-domain-out study on DomainNet: for each of the six domains, we train a separate diffusion model with that domain removed from both prompt collection and diffusion training, then evaluate the resulting model on the held-out domain's test set. Table~\ref{tab:novel_domain} reports the held-out accuracies. Across all six held-out conditions, DiffPrompt's held-out accuracy averages $58.8$\%, only $1.1$ points above zero-shot CLIP ($57.7$\%) and well below the $67.5$\% of the full-data model. The drop is largest on visually distinctive domains (e.g., \textit{quickdraw}, $30.8\to15.8$) and mild on visually conventional ones (e.g., \textit{real}, $86.4\to81.9$, where the prompts learned on the remaining five domains transfer enough to remain reasonably useful). This is by design: when the held-out domain is far from the training manifold, the diffusion model has no prompt to interpolate to, and sampling reverts to an essentially uninformed prompt; when the held-out domain is close to the manifold, neighboring prompts still partially apply. The result clarifies the scope of RDCA: DiffPrompt is precisely tuned to recurring, in-distribution domains and should be paired with an explicit OOD-detection and fallback mechanism for environments where genuinely novel domains may appear.

\begin{table}[h]
  \centering
  \caption{Leave-one-domain-out study on DomainNet. For each cell in the ``DiffPrompt (held-out)'' row, a separate diffusion model is trained with the corresponding column's domain removed from prompt collection and diffusion training, then evaluated on that held-out domain's test set. Held-out accuracy lands near zero-shot CLIP, indicating that DiffPrompt's prompt manifold does not generalize to genuinely novel domains.}
  \setlength{\tabcolsep}{1.2mm}{
  \begin{tabular}{l|cccccc|c}
    \toprule
    \textbf{Method} & clip & info & paint & quick & real & sketch & \textbf{Mean} \\
    \midrule
    Zero-shot (CLIP)         & 71.0 & 47.6 & 66.2 & 13.9 & 83.7 & 63.5 & 57.7 \\
    DiffPrompt (held-out)    & 73.6 & 51.6 & 65.8 & 15.8 & 81.9 & 63.8 & 58.8 \\
    \rowcolor{cvprblue!20}
    DiffPrompt (full data)   & 79.7 & 59.2 & 77.1 & 30.8 & 86.4 & 72.0 & 67.5 \\
    \bottomrule
  \end{tabular}}
  \label{tab:novel_domain}
\end{table}

\section{Limitations}
\label{sec:limitations}

RDCA focuses on the efficient reuse of knowledge in environments with predictable, recurring distributions, and DiffPrompt is accordingly designed to map input batches onto a learned manifold of domain-specific prompts. Four limitations follow from this design and from the analyses in Section~\ref{sec:ablations}.

\textit{(i) Novel domains.} DiffPrompt does not account for truly novel, out-of-distribution domains that were not seen during prompt collection. On a held-out domain its accuracy falls to near the zero-shot level (Table~\ref{tab:novel_domain}). Continual TTA methods adapt to such novelty through online optimization, at the cost of the inefficiency and instability observed in the long-term recurring scenarios that RDCA prioritizes. The two are complementary: DiffPrompt would serve the recurring domains, and an out-of-distribution detector would hand novel domains to continual TTA. Uncertainty estimates derived from the diffusion sampling process could serve as such a detector.

\textit{(ii) Homogeneous batches.} One prompt is generated per batch and applied to every sample in it, so the samples in a batch are assumed to come from the same domain, as in continual TTA methods that adapt from batch statistics~\cite{wang2022CoTTA, yuan2023RoTTA}. This assumption is reasonable in the recurring-domain regimes RDCA targets, where domains change at a coarse temporal granularity (e.g., diurnal or seasonal). Mixed-domain batches are outside our evaluation, and handling them calls for per-sample condition estimation or explicit transition detection.

\textit{(iii) Small conditioning batches.} The condition is estimated from the statistics of a single batch. With very small batches the estimate becomes noisy. At $B{=}2$ the across-trial standard deviation rises to about 9 points on some domains, and an occasional batch yields a prompt around 20 points worse than typical (Figure~\ref{fig:bs_sweep}). Deployments that receive only a few images per step can accumulate the condition over a sliding window or average several sampled prompts.

\textit{(iv) Latency.} With 1000 denoising steps, generating a prompt costs about 10\,s per batch on the NVIDIA RTX A4500 GPU used in our experiments. Reusing a prompt across batches would amortize this cost but requires detecting domain changes in the stream, which we leave, together with fast diffusion solvers, to future work.

\section{Conclusion}
We introduce Recurring-Domain Continual Adaptation (RDCA), a setting that models sequential and recurring in-distribution data streams, reflecting practical deployment scenarios overlooked by prior work. To address this challenge, we propose DiffPrompt, a diffusion-based framework that learns the distribution of domain-specific prompts and generates them conditioned on incoming data to adapt a frozen foundation model. By avoiding online parameter updates, DiffPrompt achieves stable and resource-efficient adaptation within this setting. Experiments on DomainNet and ImageNet-C show that DiffPrompt consistently outperforms ERM and continual TTA baselines on streams of recurring in-distribution domains, validating both the effectiveness of our approach and the importance of RDCA as a realistic and non-trivial setting for continual adaptation.

\bibliography{main}

\begin{thebibliography}{10}
\providecommand{\url}[1]{#1}
\csname url@samestyle\endcsname
\providecommand{\newblock}{\relax}
\providecommand{\bibinfo}[2]{#2}
\providecommand{\BIBentrySTDinterwordspacing}{\spaceskip=0pt\relax}
\providecommand{\BIBentryALTinterwordstretchfactor}{4}
\providecommand{\BIBentryALTinterwordspacing}{\spaceskip=\fontdimen2\font plus
\BIBentryALTinterwordstretchfactor\fontdimen3\font minus
  \fontdimen4\font\relax}
\providecommand{\BIBforeignlanguage}[2]{{%
\expandafter\ifx\csname l@#1\endcsname\relax
\typeout{** WARNING: IEEEtran.bst: No hyphenation pattern has been}%
\typeout{** loaded for the language `#1'. Using the pattern for}%
\typeout{** the default language instead.}%
\else
\language=\csname l@#1\endcsname
\fi
#2}}
\providecommand{\BIBdecl}{\relax}
\BIBdecl

\bibitem{mccloskey1989catastrophic}
M.~McCloskey and N.~J. Cohen, ``Catastrophic interference in connectionist
  networks: The sequential learning problem,'' in \emph{Psychology of learning
  and motivation}.\hskip 1em plus 0.5em minus 0.4em\relax Elsevier, 1989,
  vol.~24, pp. 109--165.

\bibitem{french1999catastrophic}
R.~M. French, ``Catastrophic forgetting in connectionist networks,''
  \emph{Trends in cognitive sciences}, vol.~3, no.~4, pp. 128--135, 1999.

\bibitem{kirkpatrick2017overcoming}
J.~Kirkpatrick, R.~Pascanu, N.~Rabinowitz, J.~Veness, G.~Desjardins, A.~A.
  Rusu, K.~Milan, J.~Quan, T.~Ramalho, A.~Grabska-Barwinska \emph{et~al.},
  ``Overcoming catastrophic forgetting in neural networks,'' \emph{Proceedings
  of the national academy of sciences}, vol. 114, no.~13, pp. 3521--3526, 2017.

\bibitem{wang2024comprehensive}
L.~Wang, X.~Zhang, H.~Su, and J.~Zhu, ``A comprehensive survey of continual
  learning: theory, method and application,'' \emph{IEEE Transactions on
  Pattern Analysis and Machine Intelligence}, 2024.

\bibitem{wang2022CoTTA}
Q.~Wang, O.~Fink, L.~Van~Gool, and D.~Dai, ``Continual test-time domain
  adaptation,'' in \emph{Proceedings of the IEEE/CVF Conference on Computer
  Vision and Pattern Recognition}, 2022, pp. 7201--7211.

\bibitem{lester2021power}
B.~Lester, R.~Al-Rfou, and N.~Constant, ``The power of scale for
  parameter-efficient prompt tuning,'' \emph{arXiv preprint arXiv:2104.08691},
  2021.

\bibitem{li2021prefix}
X.~L. Li and P.~Liang, ``Prefix-tuning: Optimizing continuous prompts for
  generation,'' \emph{arXiv preprint arXiv:2101.00190}, 2021.

\bibitem{zhou2022coop}
K.~Zhou, J.~Yang, C.~C. Loy, and Z.~Liu, ``Learning to prompt for
  vision-language models,'' \emph{International Journal of Computer Vision},
  2022.

\bibitem{jia2022vpt}
M.~Jia, L.~Tang, B.-C. Chen, C.~Cardie, S.~Belongie, B.~Hariharan, and S.-N.
  Lim, ``Visual prompt tuning,'' in \emph{Proceedings of the European
  Conference on Computer Vision}, 2022, pp. 709--727.

\bibitem{2021CLIP}
A.~Radford, J.~W. Kim, C.~Hallacy, A.~Ramesh, G.~Goh, S.~Agarwal, G.~Sastry,
  A.~Askell, P.~Mishkin, J.~Clark, G.~Krueger, and I.~Sutskever, ``Learning
  transferable visual models from natural language supervision,'' in
  \emph{Proceedings of the International Conference on Machine Learning}, vol.
  139, 2021, pp. 8748--8763.

\bibitem{vapnik1998erm}
V.~N. Vapnik, V.~Vapnik \emph{et~al.}, ``Statistical learning theory,'' 1998.

\bibitem{dobler2023RMT}
M.~D{\"o}bler, R.~A. Marsden, and B.~Yang, ``Robust mean teacher for continual
  and gradual test-time adaptation,'' in \emph{Proceedings of the IEEE/CVF
  Conference on Computer Vision and Pattern Recognition}, 2023, pp. 7704--7714.

\bibitem{yuan2023RoTTA}
L.~Yuan, B.~Xie, and S.~Li, ``Robust test-time adaptation in dynamic
  scenarios,'' in \emph{Proceedings of the IEEE/CVF Conference on Computer
  Vision and Pattern Recognition}, 2023, pp. 15\,922--15\,932.

\bibitem{he2023diff_synthetic}
R.~He, S.~Sun, X.~Yu, C.~Xue, W.~Zhang, P.~Torr, S.~Bai, and X.~Qi, ``Is
  synthetic data from generative models ready for image recognition?'' in
  \emph{Proceedings of the International Conference on Learning
  Representations}, 2023.

\bibitem{chen2023diffusiondet}
S.~Chen, P.~Sun, Y.~Song, and P.~Luo, ``Diffusiondet: Diffusion model for
  object detection,'' in \emph{Proceedings of the IEEE/CVF International
  Conference on Computer Vision}, 2023, pp. 19\,830--19\,843.

\bibitem{tan2022semantic_diff}
H.~Tan, S.~Wu, and J.~Pi, ``Semantic diffusion network for semantic
  segmentation,'' in \emph{Advances in Neural Information Processing Systems},
  vol.~35, 2022, pp. 8702--8716.

\bibitem{erkocc2023hyper_diff_nerf}
Z.~Erko{\c{c}}, F.~Ma, Q.~Shan, M.~Nie{\ss}ner, and A.~Dai, ``Hyperdiffusion:
  Generating implicit neural fields with weight-space diffusion,'' in
  \emph{Proceedings of the IEEE/CVF International Conference on Computer
  Vision}, 2023, pp. 14\,300--14\,310.

\bibitem{petroni2019language}
F.~Petroni, T.~Rockt{\"a}schel, P.~Lewis, A.~Bakhtin, Y.~Wu, A.~H. Miller, and
  S.~Riedel, ``Language models as knowledge bases?'' \emph{arXiv preprint
  arXiv:1909.01066}, 2019.

\bibitem{brown2020gpt}
T.~Brown, B.~Mann, N.~Ryder, M.~Subbiah, J.~D. Kaplan, P.~Dhariwal,
  A.~Neelakantan, P.~Shyam, G.~Sastry, A.~Askell \emph{et~al.}, ``Language
  models are few-shot learners,'' in \emph{Advances in Neural Information
  Processing Systems}, vol.~33, 2020, pp. 1877--1901.

\bibitem{lester2021the_power}
B.~Lester, R.~Al-Rfou, and N.~Constant, ``The power of scale for
  parameter-efficient prompt tuning,'' \emph{arXiv preprint arXiv:2104.08691},
  2021.

\bibitem{li2021prefixtuning}
X.~L. Li and P.~Liang, ``Prefix-tuning: Optimizing continuous prompts for
  generation,'' \emph{arXiv preprint arXiv:2101.00190}, 2021.

\bibitem{liu2021prefixtuning2}
X.~Liu, K.~Ji, Y.~Fu, Z.~Du, Z.~Yang, and J.~Tang, ``P-tuning v2: Prompt tuning
  can be comparable to fine-tuning universally across scales and tasks,''
  \emph{arXiv preprint arXiv:2110.07602}, 2021.

\bibitem{yao2023v_l_prompt}
H.~Yao, R.~Zhang, and C.~Xu, ``Visual-language prompt tuning with
  knowledge-guided context optimization,'' in \emph{Proceedings of the IEEE/CVF
  Conference on Computer Vision and Pattern Recognition}, 2023, pp. 6757--6767.

\bibitem{zhu2023prompt_aligned}
B.~Zhu, Y.~Niu, Y.~Han, Y.~Wu, and H.~Zhang, ``Prompt-aligned gradient for
  prompt tuning,'' in \emph{Proceedings of the IEEE/CVF International
  Conference on Computer Vision}, 2023, pp. 15\,659--15\,669.

\bibitem{chi2025learning}
Z.~Chi, L.~Gu, H.~Liu, Z.~Wang, Y.~Wu, Y.~Wang, and K.~N. Plataniotis,
  ``Learning to adapt frozen clip for few-shot test-time domain adaptation,''
  in \emph{The Thirteenth International Conference on Learning
  Representations}, 2025.

\bibitem{10268993}
S.~Chen, Q.~Xu, Y.~Ma, Y.~Qiao, and Y.~Wang, ``Attentive snippet prompting for
  video retrieval,'' \emph{IEEE Transactions on Multimedia}, vol.~26, pp.
  4348--4359, 2024.

\bibitem{10239444}
Y.~Zeng, N.~Han, K.~Pan, and Q.~Jin, ``Temporally language grounding with
  multi-modal multi-prompt tuning,'' \emph{IEEE Transactions on Multimedia},
  vol.~26, pp. 3366--3377, 2024.

\bibitem{10418536}
Y.~Shi, X.~Wu, H.~Lin, and J.~Luo, ``Commonsense knowledge prompting for
  few-shot action recognition in videos,'' \emph{IEEE Transactions on
  Multimedia}, vol.~26, pp. 8395--8405, 2024.

\bibitem{zhou2022cocoop}
K.~Zhou, J.~Yang, C.~C. Loy, and Z.~Liu, ``Conditional prompt learning for
  vision-language models,'' in \emph{Proceedings of the IEEE/CVF Conference on
  Computer Vision and Pattern Recognition}, 2022, pp. 16\,816--16\,825.

\bibitem{dosovitskiy2021vit}
A.~Dosovitskiy, L.~Beyer, A.~Kolesnikov, D.~Weissenborn, X.~Zhai,
  T.~Unterthiner, M.~Dehghani, M.~Minderer, G.~Heigold, S.~Gelly, J.~Uszkoreit,
  and N.~Houlsby, ``An image is worth 16x16 words: Transformers for image
  recognition at scale,'' in \emph{Proceedings of the International Conference
  on Learning Representations}, 2021.

\bibitem{chiadapting}
Z.~Chi, L.~Gu, T.~Zhong, H.~Liu, Y.~YU, K.~N. Plataniotis, and Y.~Wang,
  ``Adapting to distribution shift by visual domain prompt generation,'' in
  \emph{The Twelfth International Conference on Learning Representations},
  2024.

\bibitem{hoffman2014continuous}
J.~Hoffman, T.~Darrell, and K.~Saenko, ``Continuous manifold based adaptation
  for evolving visual domains,'' in \emph{Proceedings of the IEEE/CVF
  Conference on Computer Vision and Pattern Recognition}, 2014, pp. 867--874.

\bibitem{wul2018evolving}
M.~Wulfmeier, A.~Bewley, and I.~Posner, ``Incremental adversarial domain
  adaptation for continually changing environments,'' 2018, pp. 4489--4495.

\bibitem{Volpi_2021_continual_adapt}
R.~Volpi, D.~Larlus, and G.~Rogez, ``Continual adaptation of visual
  representations via domain randomization and meta-learning,'' in
  \emph{Proceedings of the IEEE/CVF Conference on Computer Vision and Pattern
  Recognition}, 2021, pp. 4443--4453.

\bibitem{liu2020evolving}
H.~Liu, M.~Long, J.~Wang, and Y.~Wang, ``Learning to adapt to evolving
  domains,'' in \emph{Advances in Neural Information Processing Systems},
  vol.~33, 2020, pp. 22\,338--22\,348.

\bibitem{kumar2020evolving}
A.~Kumar, T.~Ma, and P.~Liang, ``Understanding self-training for gradual domain
  adaptation,'' in \emph{Proceedings of the International Conference on Machine
  Learning}, 2020, pp. 5468--5479.

\bibitem{wang2021tent}
D.~Wang, E.~Shelhamer, S.~Liu, B.~Olshausen, and T.~Darrell, ``Tent: Fully
  test-time adaptation by entropy minimization,'' in \emph{Proceedings of the
  International Conference on Learning Representations}, 2021.

\bibitem{boudiaf2022LAME}
M.~Boudiaf, R.~Mueller, I.~Ben~Ayed, and L.~Bertinetto, ``Parameter-free online
  test-time adaptation,'' in \emph{Proceedings of the IEEE/CVF Conference on
  Computer Vision and Pattern Recognition}, 2022, pp. 8344--8353.

\bibitem{niu2023SAR}
S.~Niu, J.~Wu, Y.~Zhang, Z.~Wen, Y.~Chen, P.~Zhao, and M.~Tan, ``Towards stable
  test-time adaptation in dynamic wild world,'' in \emph{Proceedings of the
  International Conference on Learning Representations}, 2023.

\bibitem{wang2024datta}
Z.~Wang, Z.~Chi, Y.~Wu, L.~Gu, Z.~Liu, K.~Plataniotis, and Y.~Wang,
  ``Distribution alignment for fully test-time adaptation with dynamic online
  data streams,'' in \emph{European Conference on Computer Vision}.\hskip 1em
  plus 0.5em minus 0.4em\relax Springer, 2024, pp. 332--349.

\bibitem{10347466}
W.~Li, B.-B. Gao, B.~Xia, J.~Wang, J.~Liu, Y.~Liu, C.~Wang, and F.~Zheng,
  ``Cross-modal alternating learning with task-aware representations for
  continual learning,'' \emph{IEEE Transactions on Multimedia}, vol.~26, pp.
  5911--5924, 2024.

\bibitem{10520827}
Q.~Wang, R.~Wang, Y.~Li, D.~Wei, H.~Wang, K.~Ma, Y.~Zheng, and D.~Meng,
  ``Relational experience replay: Continual learning by adaptively tuning
  task-wise relationship,'' \emph{IEEE Transactions on Multimedia}, vol.~26,
  pp. 9683--9698, 2024.

\bibitem{10553275}
L.~Zhang, J.~Zhao, Q.~Wu, L.~Pan, and H.~Li, ``Infoucl: Learning informative
  representations for unsupervised continual learning,'' \emph{IEEE
  Transactions on Multimedia}, vol.~26, pp. 10\,779--10\,791, 2024.

\bibitem{10891550}
Y.~Cui, J.~Zhao, Z.~Yu, R.~Cai, X.~Wang, L.~Jin, A.~C. Kot, L.~Liu, and X.~Li,
  ``Cmoa: Contrastive mixture of adapters for generalized few-shot continual
  learning,'' \emph{IEEE Transactions on Multimedia}, vol.~27, pp. 5533--5547,
  2025.

\bibitem{wang2022s}
Y.~Wang, Z.~Huang, and X.~Hong, ``S-prompts learning with pre-trained
  transformers: An occam’s razor for domain incremental learning,''
  \emph{Advances in Neural Information Processing Systems}, vol.~35, pp.
  5682--5695, 2022.

\bibitem{byunexpert}
Y.~Byun, S.~V. Mehta, S.~Garg, E.~Strubell, M.~Oberst, B.~Wilder, and Z.~C.
  Lipton, ``Expert routing with synthetic data for domain incremental
  learning,'' \emph{Transactions on Machine Learning Research}, 2025.

\bibitem{mirza2022efficient}
M.~J. Mirza, M.~Masana, H.~Possegger, and H.~Bischof, ``An efficient
  domain-incremental learning approach to drive in all weather conditions,'' in
  \emph{Proceedings of the IEEE/CVF Conference on Computer Vision and Pattern
  Recognition}, 2022, pp. 3001--3011.

\bibitem{shi2023unified}
H.~Shi and H.~Wang, ``A unified approach to domain incremental learning with
  memory: Theory and algorithm,'' in \emph{Advances in Neural Information
  Processing Systems}, 2023.

\bibitem{yu2024moeadapters}
J.~Yu, Y.~Zhuge, L.~Zhang, P.~Hu, D.~Wang, H.~Lu, and Y.~He, ``Boosting
  continual learning of vision-language models via mixture-of-experts
  adapters,'' in \emph{Proceedings of the IEEE/CVF Conference on Computer
  Vision and Pattern Recognition}, 2024, pp. 23\,219--23\,230.

\bibitem{chen2025arc}
H.~Chen, M.~Goldblum, Z.~Wu, and Y.-G. Jiang, ``Adaptive retention \&
  correction: Test-time training for continual learning,'' in \emph{The
  Thirteenth International Conference on Learning Representations (ICLR)},
  2025.

\bibitem{singh2024cftd}
V.~Singh, R.~Aljundi, and E.~Belilovsky, ``Controlling forgetting with
  test-time data in continual learning,'' \emph{arXiv preprint
  arXiv:2406.13653}, 2024.

\bibitem{ho2020ddpm}
J.~Ho, A.~Jain, and P.~Abbeel, ``Denoising diffusion probabilistic models,'' in
  \emph{Advances in Neural Information Processing Systems}, vol.~33, 2020, pp.
  6840--6851.

\bibitem{luo2022understanding_diffusion}
C.~Luo, ``Understanding diffusion models: A unified perspective,'' \emph{arXiv
  preprint arXiv:2208.11970}, 2022.

\bibitem{rombach2022stable_diffusion}
R.~Rombach, A.~Blattmann, D.~Lorenz, P.~Esser, and B.~Ommer, ``High-resolution
  image synthesis with latent diffusion models,'' in \emph{Proceedings of the
  IEEE/CVF Conference on Computer Vision and Pattern Recognition}, 2022, pp.
  10\,684--10\,695.

\bibitem{dhariwal2021diff_beats_gan}
P.~Dhariwal and A.~Nichol, ``Diffusion models beat gans on image synthesis,''
  in \emph{Advances in Neural Information Processing Systems}, vol.~34, 2021,
  pp. 8780--8794.

\bibitem{peebles2023scale_diff}
W.~Peebles and S.~Xie, ``Scalable diffusion models with transformers,'' in
  \emph{Proceedings of the IEEE/CVF International Conference on Computer
  Vision}, 2023, pp. 4195--4205.

\bibitem{croitoru2023diff_survey_vision}
F.-A. Croitoru, V.~Hondru, R.~T. Ionescu, and M.~Shah, ``Diffusion models in
  vision: A survey,'' \emph{IEEE Transactions on Pattern Analysis and Machine
  Intelligence}, 2023.

\bibitem{trabucco2024diff_augmentation}
B.~Trabucco, K.~Doherty, M.~A. Gurinas, and R.~Salakhutdinov, ``Effective data
  augmentation with diffusion models,'' in \emph{Proceedings of the
  International Conference on Learning Representations}, 2024.

\bibitem{li2023diff_classifier}
A.~C. Li, M.~Prabhudesai, S.~Duggal, E.~Brown, and D.~Pathak, ``Your diffusion
  model is secretly a zero-shot classifier,'' in \emph{Proceedings of the
  IEEE/CVF International Conference on Computer Vision}, 2023, pp. 2206--2217.

\bibitem{du2023protodiff}
Y.~Du, Z.~Xiao, S.~Liao, and C.~G.~M. Snoek, ``Protodiff: Learning to learn
  prototypical networks by task-guided diffusion,'' in \emph{Advances in Neural
  Information Processing Systems}, 2023.

\bibitem{prabhudesai2024diffTTA}
M.~Prabhudesai, T.-W. Ke, A.~Li, D.~Pathak, and K.~Fragkiadaki, ``Test-time
  adaptation of discriminative models via diffusion generative feedback,'' in
  \emph{Advances in Neural Information Processing Systems}, 2023.

\bibitem{nava2023hyper_diff}
E.~Nava, S.~Kobayashi, Y.~Yin, R.~K. Katzschmann, and B.~F. Grewe,
  ``Meta-learning via classifier(-free) diffusion guidance,''
  \emph{Transactions on Machine Learning Research}, 2023.

\bibitem{wang2024nndiffusion}
K.~Wang, Z.~Xu, Y.~Zhou, Z.~Zang, T.~Darrell, Z.~Liu, and Y.~You, ``Neural
  network diffusion,'' \emph{arXiv preprint arXiv:2402.13144}, 2024.

\bibitem{yan2025diffprompt}
W.~Yan, W.~Lin, Z.~Guo, Y.~Wang, F.~Feng, X.~Yang, Z.~Wang, and T.~Jin,
  ``Diff-prompt: Diffusion-driven prompt generator with mask supervision,'' in
  \emph{The Thirteenth International Conference on Learning Representations
  (ICLR)}, 2025.

\bibitem{ganin2016domain_adversarial}
Y.~Ganin, E.~Ustinova, H.~Ajakan, P.~Germain, H.~Larochelle, F.~Laviolette,
  M.~March, and V.~Lempitsky, ``Domain-adversarial training of neural
  networks,'' \emph{Journal of machine learning research}, vol.~17, no.~59, pp.
  1--35, 2016.

\bibitem{ganin2015domain_backpropagation}
Y.~Ganin and V.~Lempitsky, ``Unsupervised domain adaptation by
  backpropagation,'' in \emph{Proceedings of the International Conference on
  Machine Learning}, 2015, pp. 1180--1189.

\bibitem{sun2016coral}
B.~Sun and K.~Saenko, ``Deep coral: Correlation alignment for deep domain
  adaptation,'' in \emph{ECCV Workshops}, 2016, pp. 443--450.

\bibitem{peng2019domainnet}
X.~Peng, Q.~Bai, X.~Xia, Z.~Huang, K.~Saenko, and B.~Wang, ``Moment matching
  for multi-source domain adaptation,'' in \emph{Proceedings of the IEEE/CVF
  International Conference on Computer Vision}, 2019, pp. 1406--1415.

\bibitem{robustbench}
F.~Croce, M.~Andriushchenko, V.~Sehwag, E.~Debenedetti, N.~Flammarion,
  M.~Chiang, P.~Mittal, and M.~Hein, ``Robustbench: a standardized adversarial
  robustness benchmark,'' in \emph{Advances in Neural Information Processing
  Systems}, 2021.

\bibitem{song2023ecotta}
J.~Song, J.~Lee, I.~S. Kweon, and S.~Choi, ``Ecotta: Memory-efficient continual
  test-time adaptation via self-distilled regularization,'' in
  \emph{Proceedings of the IEEE/CVF Conference on Computer Vision and Pattern
  Recognition}, 2023, pp. 11\,920--11\,929.

\bibitem{shu2022test}
M.~Shu, W.~Nie, D.-A. Huang, Z.~Yu, T.~Goldstein, A.~Anandkumar, and C.~Xiao,
  ``Test-time prompt tuning for zero-shot generalization in vision-language
  models,'' in \emph{Advances in Neural Information Processing Systems},
  vol.~35, 2022, pp. 14\,274--14\,289.

\bibitem{loshchilov2018adamw}
I.~Loshchilov and F.~Hutter, ``Decoupled weight decay regularization,'' in
  \emph{Proceedings of the International Conference on Learning
  Representations}, 2019.

\bibitem{ha2017hypernetworks}
D.~Ha, A.~M. Dai, and Q.~V. Le, ``Hypernetworks,'' in \emph{Proceedings of the
  International Conference on Learning Representations}, 2017.

\end{thebibliography}
\bibliographystyle{IEEEtran}

\vfill

\end{document}